\documentclass[letterpaper]{article} 
\usepackage{aaai2027}  
\usepackage[hyphens]{url}  
\usepackage{graphicx} 
\usepackage{natbib}  
\usepackage{caption} 
\usepackage{booktabs}
\usepackage{adjustbox}
\usepackage{amsmath}
\usepackage{amssymb}
\usepackage{multirow}
\usepackage{colortbl}
\usepackage{xspace}

\usepackage{listings}
\usepackage{tcolorbox}
\usepackage{enumitem}

\tcbset{
  promptbox/.style={
    width=\linewidth,
    top=8pt,
    bottom=2pt,
    left=4pt,
    right=4pt,
    colback=gray!1!white,
    colframe=black,
    colbacktitle=black,
    enhanced,
    center,
    fontupper=\normalsize,
    before upper={%
      \setlength{\parskip}{0pt}%
      \setlength{\parindent}{0pt}%
      \setlist[itemize]{%
        nosep,
        leftmargin=1.35em,
        labelsep=0.35em,
        topsep=0.5pt,
        itemsep=1pt,
        parsep=0pt,
        partopsep=0pt
      }%
    },
    attach boxed title to top left={yshift=-0.1in,xshift=0.15in},
    boxed title style={boxrule=0pt,colframe=white,},
  }
}

\tcbuselibrary{skins,listings,breakable}

\newtcblisting{promptcode}[1][]{
  listing only,
  enhanced,
  breakable,
  width=\linewidth,
  colback=gray!4!white,
  colframe=gray!45!black,
  colbacktitle=gray!12!white,
  coltitle=black,
  fonttitle=\bfseries\scriptsize,
  boxrule=0.35pt,
  arc=1pt,
  left=3pt,
  right=3pt,
  top=2pt,
  bottom=2pt,
  boxsep=1pt,
  before skip=3pt,
  after skip=3pt,
  listing options={
    basicstyle=\ttfamily\scriptsize,
    columns=fullflexible,
    keepspaces=true,
    showstringspaces=false,
    breaklines=true,
    breakatwhitespace=false,
    postbreak={\mbox{\scriptsize$\hookrightarrow$ }}
  },
  #1
}

\newtcolorbox{promptbox}[2][]{promptbox,title=#2,#1}
\newcounter{case}
\newtcolorbox{casebox}[2][]{%
  before upper={\refstepcounter{case}},
  colframe=black!80!black,
  colback=gray!10!white,
  colbacktitle=black!80!white,
  coltitle=white,
  boxrule=0.5mm,
  enhanced,
  rounded corners,
  width=\linewidth,
  title=\textbf{Case Study #2},
  #1
}

\usepackage{capt-of}
\usepackage{tabularx}
\usepackage{array}

\definecolor{mygreen}{HTML}{298D66}
\definecolor{myred}{HTML}{F94153}
\definecolor{tts_or}{HTML}{8AD879}
\definecolor{tts_sc}{HTML}{53D2DC}
\definecolor{grpo}{HTML}{3C5488}
\definecolor{gspo}{HTML}{8491B4}
\definecolor{srpo}{HTML}{4DBBD5}
\definecolor{octopus}{HTML}{669999}
\newcolumntype{L}{>{\hspace{2.2pt}}l<{\hspace{2.2pt}}}
\newcolumntype{Y}{>{\hspace{2.2pt}\centering\arraybackslash}X<{\hspace{2.2pt}}}

\newcounter{mobcase}
\newtcolorbox{mobcasebox}[2][]{%
  before upper={\refstepcounter{mobcase}},
  colframe=black!80!black,
  colback=gray!7!white,
  colbacktitle=black!80!white,
  coltitle=white,
  boxrule=0.45mm,
  enhanced,
  sharp corners,
  width=\linewidth,
  left=4pt,right=4pt,top=3pt,bottom=3pt,
  boxsep=2pt,
  title=\textbf{Case Study #2},
  #1
}

\lstdefinestyle{mobtrace}{%
  basicstyle=\ttfamily\fontsize{5.55}{5.95}\selectfont,
  numbers=none,
  xleftmargin=0pt,
  columns=fullflexible,
  keepspaces=true,
  showstringspaces=false,
  breaklines=true,
  breakatwhitespace=false,
  aboveskip=0pt,
  belowskip=0pt,
  literate={é}{{\'e}}1 {è}{{\`e}}1 {É}{{\'E}}1 {–}{{--}}1
}
\lstdefinestyle{mobplanner}{%
  basicstyle=\ttfamily\fontsize{5.45}{5.85}\selectfont,
  numbers=none,
  xleftmargin=0pt,
  columns=fullflexible,
  keepspaces=true,
  showstringspaces=false,
  breaklines=true,
  breakatwhitespace=false,
  aboveskip=0pt,
  belowskip=0pt,
  literate={é}{{\'e}}1 {è}{{\`e}}1 {É}{{\'E}}1 {–}{{--}}1
}
\lstdefinestyle{mobjson}{%
  basicstyle=\ttfamily\fontsize{5.45}{5.85}\selectfont,
  numbers=none,
  xleftmargin=0pt,
  columns=fullflexible,
  keepspaces=true,
  showstringspaces=false,
  breaklines=true,
  breakatwhitespace=false,
  aboveskip=0pt,
  belowskip=0pt
}

\lstnewenvironment{mobplannerbox}{%
  \lstset{style=mobplanner,frame=single,framerule=0.25pt,framesep=2pt,
    backgroundcolor=\color{gray!4!white},rulecolor=\color{gray!50!black},
    aboveskip=1.5pt,belowskip=1.5pt}%
}{}
\lstnewenvironment{mobreasonbox}{%
  \lstset{style=mobtrace,frame=single,framerule=0.25pt,framesep=2pt,
    backgroundcolor=\color{gray!4!white},rulecolor=\color{gray!50!black},
    aboveskip=1.5pt,belowskip=1.5pt}%
}{}
\lstnewenvironment{mobtoolcallbox}{%
  \lstset{style=mobtrace,frame=single,framerule=0.25pt,framesep=2pt,
    backgroundcolor=\color{blue!3!white},rulecolor=\color{blue!45!black},
    aboveskip=1.5pt,belowskip=1.5pt}%
}{}
\lstnewenvironment{mobtoolrespbox}{%
  \lstset{style=mobtrace,frame=single,framerule=0.25pt,framesep=2pt,
    backgroundcolor=\color{green!3!white},rulecolor=\color{green!45!black},
    aboveskip=1.5pt,belowskip=1.5pt}%
}{}
\lstnewenvironment{mobtrailbox}{%
  \lstset{style=mobtrace,frame=single,framerule=0.25pt,framesep=2pt,
    backgroundcolor=\color{orange!5!white},rulecolor=\color{orange!55!black},
    aboveskip=1.5pt,belowskip=1.5pt}%
}{}
\lstnewenvironment{mobjsonbox}{%
  \lstset{style=mobjson,frame=single,framerule=0.25pt,framesep=3pt,
    backgroundcolor=\color{gray!2!white},rulecolor=\color{black!55!white},
    aboveskip=1.5pt,belowskip=0pt}%
}{}

\definecolor{mygreen}{HTML}{298D66}
\definecolor{gspo}{HTML}{8491B4}

\newcommand{\name}{MobiWeaver\xspace}
\newcommand{\sftname}{\name-SFT-58K\xspace}
\newcommand{\rlname}{\name-RL-50K\xspace}

\title{MobiWeaver: A Multi-Agent Framework for Human Mobility Generation with Action-Level Credit Assignment}
\author{
    Yongyao Wang\textsuperscript{\rm 1,\rm 2}\equalcontrib,
    Ziqi Miao\textsuperscript{\rm 1,\rm 3}\equalcontrib,
    Xie Yu\textsuperscript{\rm 1,\rm 2},
    Jingyuan Wang\textsuperscript{\rm 1,\rm 2,\rm 4}\corresponding,
    Chao Li\textsuperscript{\rm 1,\rm 2},
    Lijun Li\textsuperscript{\rm 3}\corresponding
}
\affiliations{
    \textsuperscript{\rm 1}School of Computer Science and Engineering, Beihang University, Beijing, China\\
    \textsuperscript{\rm 2}MOE Engineering Research Center of Advanced Computer Application Technology, Beihang University, China\\
    \textsuperscript{\rm 3}Shanghai Artificial Intelligence Laboratory, Shanghai, China\\
    \textsuperscript{\rm 4}School of Economics and Management, Beihang University, Beijing, China
}

\begin{document}

\maketitle

\begin{abstract}
Human mobility generation aims to synthesize realistic point-of-interest (POI) trajectories for individual users, which requires a model to capture both transferable mobility regularities and fine-grained POI decision processes. Existing Large Language Model (LLM) approaches typically use a single policy to jointly optimize these two objectives, potentially causing gradient conflicts. Meanwhile, standard rollout-level reinforcement learning overlooks the heterogeneity of POI decisions, thereby introducing noisy credit signals. To address this challenge, we propose \name, a hierarchical multi-agent framework for human mobility generation. \name decomposes generation into a city-agnostic planner that predicts coarse itineraries and a tool-augmented searcher that grounds these itineraries to concrete trajectories. To stabilize training, we further introduce Tool-Anchored Credit Policy Optimization (TACPO). TACPO localizes POI-related action tokens and converts rollout-level advantage into action-level credit signals using effectiveness-aware and position-aware advantage rescaling. TACPO protects valuable search actions from downstream failures and emphasizes early decisions that anchor subsequent mobility generation. Experiments on three held-out cities show that \name achieves the best performance across five JSD metrics and reduces the average JSD by $16.59\%$ relative to the second-best baseline for each city-metric pair.
\end{abstract}


\section{Introduction}
\label{sec:intro}

\begin{figure}[t]
  \centering
  \includegraphics[width=0.9\linewidth, trim=0 1.13cm 0 0, clip]{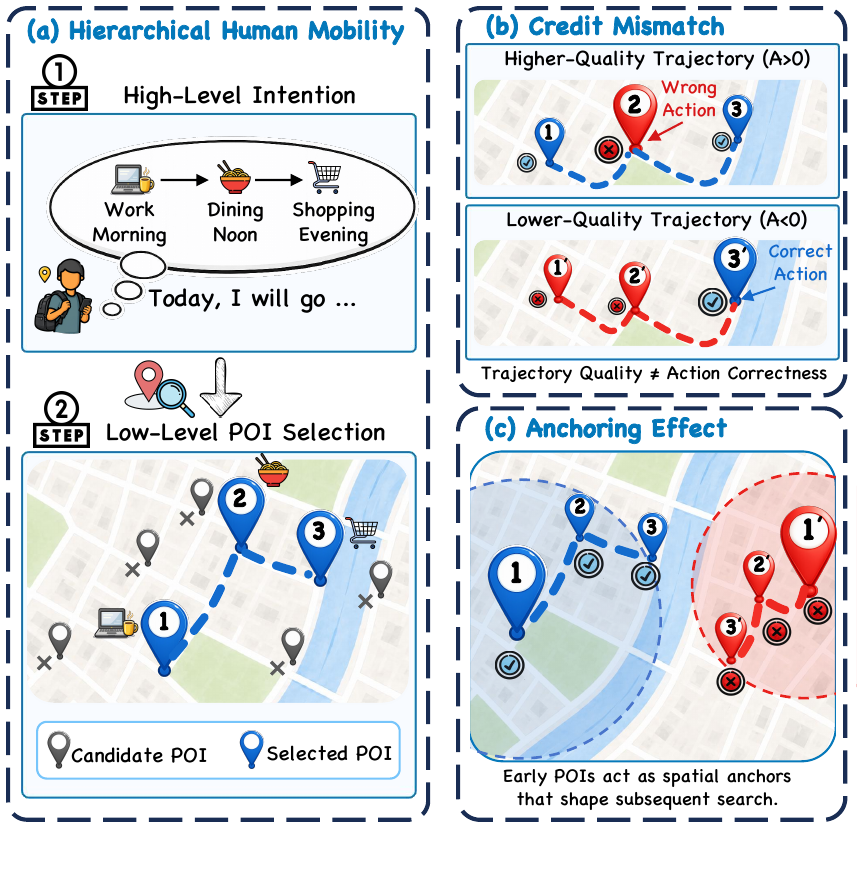}
  \caption{\textbf{(a)} Human mobility naturally involves high-level itinerary planning followed by low-level POI selection.
\textbf{(b)} Rollout quality does not faithfully reflect the correctness of each POI action.
\textbf{(c)} Early POIs act as spatial anchors for subsequent search, causing early errors to propagate and affect later POI choices.
}
    \label{fig:intro}
\end{figure}

Human mobility generation aims to synthesize realistic point-of-interest (POI) trajectories for individual users. By providing data support for downstream applications such as urban planning~\cite{wang2020review}, traffic simulation~\cite{bassolas2019mobile}, and epidemic control~\cite{chen2022strategic}, this task serves as a foundation for urban computing~\cite{yu2025bigcity,pan2026agentcity,10.24963/ijcai.2026/729,liu2024full,jiang2026neuralized}. Realistic mobility generation requires two complementary capabilities: inferring an individual's mobility intentions from behavioral regularities, and grounding these intentions into concrete POIs under city-specific spatial constraints.

In recent years, Large Language Models (LLMs)~\cite{huang2026step,pan2026rosa} enable an end-to-end agentic paradigm for human mobility generation~\cite{llmob,mobagent,copb}. A single policy analyzes serialized user profiles and historical trajectories, uses external retrieval tools to select concrete POIs, and leaves mobility intentions implicit in the reasoning and selection process. The policy is then optimized using vanilla Group Relative Policy Optimization (GRPO)~\cite{grpo}. However, this paradigm overlooks the hierarchy of human mobility decisions and the heterogeneity of individual POI decisions.

As illustrated in Figure~\ref{fig:intro}, this mismatch manifests in three aspects. First, people typically form a coarse itinerary before selecting concrete POIs, whereas the end-to-end paradigm uses a single policy to jointly learn high-level intention planning and low-level POI grounding. This coupling may introduce gradient conflicts between modeling user routines and learning tool-based retrieval strategies~\cite{qin2025gradps,wang2026tabsieve}. Second, the overall trajectory quality may disagree with the local effectiveness of an individual POI choice: a higher-quality rollout may still contain wrong selections, while a lower-quality rollout may include correct ones. Third, POI choices are not equally influential. Early selections become spatial anchors for subsequent search, causing their effects and errors to propagate farther along the trajectory. Nevertheless, vanilla GRPO assigns the same rollout-level advantage to all actions, producing coarse-grained and potentially misleading credit signals~\cite{feng2026group,ziqi2026grounding,miao2026seeingyouperceptionreasoningcoevolution}.

To address these challenges, we propose \name, a hierarchical multi-agent framework for mobility generation. \name employs a \emph{planner} to infer a coarse time-category itinerary, making the user's high-level mobility intentions explicit. Conditioned on this itinerary, a tool-augmented \emph{searcher} progressively grounds each planned activity into a concrete POI. This decomposition separates semantic intention modeling from spatial grounding, reducing optimization interference. Moreover, because city-specific spatial facts are accessed through external retrieval tools rather than encoded in policy parameters, \name can transfer to a new city by replacing the mobility database without parameter updates.

To provide fine-grained supervision for the searcher, we introduce Tool-Anchored Credit Policy Optimization (TACPO), which localizes the tokens responsible for each POI decision and converts rollout-level advantages into action-level credit signals. TACPO applies \emph{Effectiveness-Aware Rescaling} to protect locally effective POI selections in negative-advantage rollouts and suppress ineffective selections in positive-advantage rollouts. It further applies \emph{Position-Aware Rescaling} to assign larger credit to earlier POI decisions according to their stronger anchoring effects on subsequent search. Overall, our main contributions are summarized as follows:
\begin{itemize}
    \item We propose \name, a novel hierarchical multi-agent framework that decouples human mobility generation into high-level intention planning and low-level POI grounding.
    \name transfers to a new city using its mobility database, without updating parameters.
    \item We introduce TACPO, a credit-aware reinforcement learning algorithm that assigns action-level credit according to the local effectiveness and sequential position of each POI decision.
    \item Extensive experiments on three held-out cities demonstrate that \name generates high-fidelity mobility trajectories in cross-city scenarios.
\end{itemize}

\begin{figure*}[!t]
  \centering
  \includegraphics[width=\linewidth]{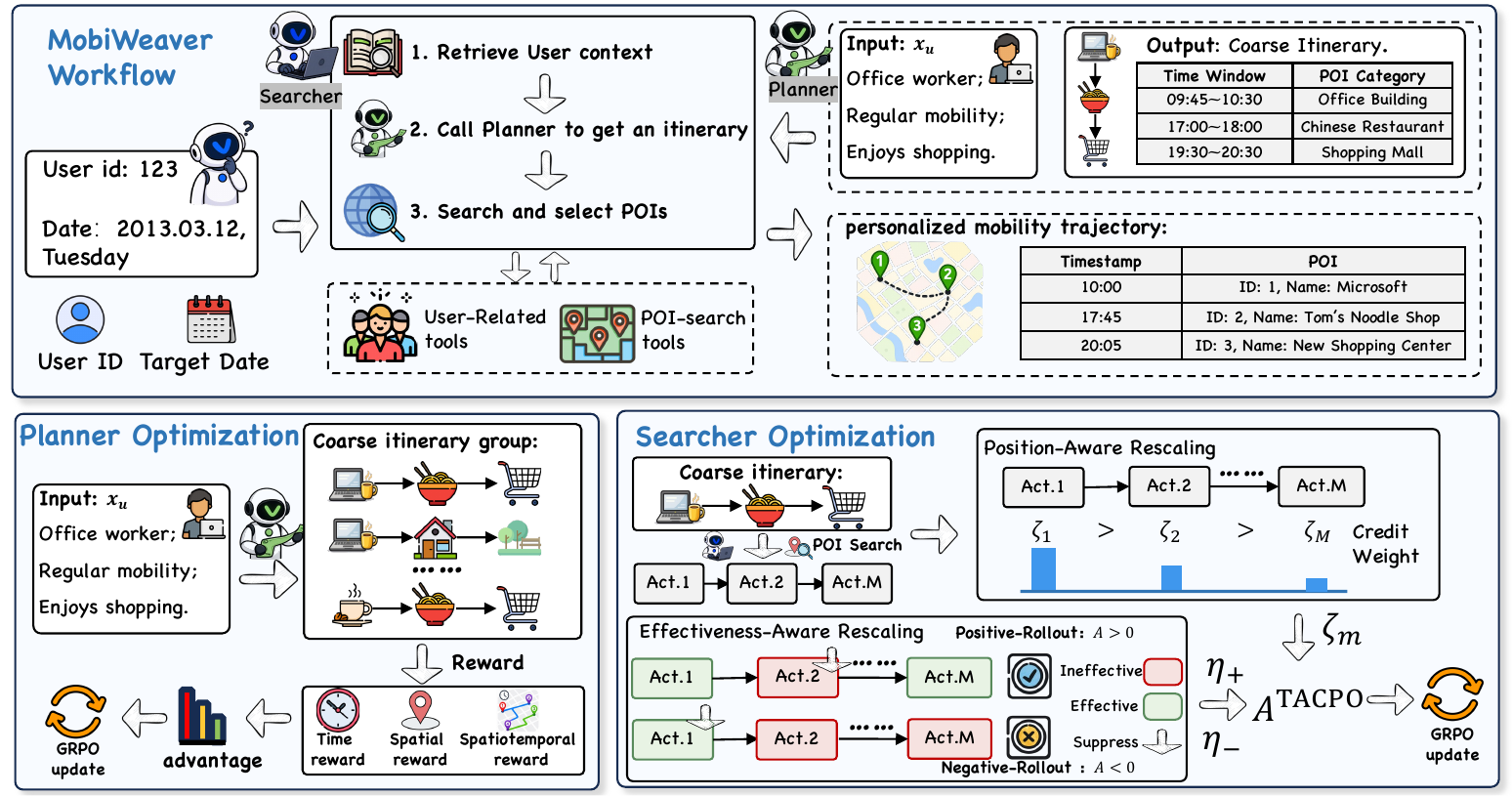}
  \caption{Overview of the \name agent workflow and training pipeline.
The planner generates a coarse itinerary, and the searcher grounds it into timestamped POIs with retrieval tools.
The planner is trained with SFT and GRPO, and the searcher is optimized by TACPO with action-level credit assignment.}
  \label{fig:method}
\end{figure*}

\section{Method}
\label{sec:method}

\subsection{Preliminaries}
\label{sec:preliminary}

A mobility trajectory is a time-ordered sequence of check-ins
$Y^*=\langle y_1^*,\ldots,y_N^*\rangle$, where each
$y_n^*=(t_n^*,p_n^*,c_n^*)$ records the timestamp, POI ID, and category
of the $n$-th visit.
Given a user $u$ and a target date $d$, let $\mathcal{U}_{u,d}$ denote
the input context comprising the user profile, historical trajectories,
and temporal metadata.
The task is to generate $\hat{Y}=\langle\hat{y}_1,\ldots,\hat{y}_M\rangle$
with $\hat{y}_m=(\hat{t}_m,\hat{p}_m,\hat{c}_m)$.
In the agentic setting, the model produces an action-augmented
rollout $o=\langle a_1,\hat{y}_1,\ldots,a_M,\hat{y}_M\rangle$,
where each $a_m$ encompasses chain-of-thought reasoning, tool calls,
and tool observations. $\hat{Y}$ is recovered by stripping all actions.

\subsection{Hierarchical Agentic Mobility Generation}
\label{sec:hierarchical}

Generating realistic trajectories requires two qualitatively different
capabilities: \emph{high-level intention planning} and \emph{low-level POI grounding}. The former captures a user's long-range preferences and daily rhythms to decide \emph{where} and \emph{when} to go, while the latter resolves abstract intents into POIs under spatial constraints.
Joint training conflicts because the two capabilities rely on disjoint
knowledge sources whose gradient signals interfere.
To address this, we propose \name, a hierarchical multi-agent framework consisting of a \emph{planner} and a \emph{searcher}. As shown in Figure~\ref{fig:method}, the planner models coarse mobility intent, while the searcher progressively expands this intent into a complete POI trajectory through iterative tool interactions.

\paragraph{Planner.}
Given $\mathcal{U}_{u,d}$, the planner produces a coarse itinerary
$\hat{\mathcal{I}}=\langle\hat{z}_1,\ldots,\hat{z}_M\rangle$, where
each item $\hat{z}_m=(\hat{\omega}_m,\hat{c}_m)$ specifies an activity
time window $\hat{\omega}_m=[\hat{b}_m,\hat{e}_m]$ and a POI category,
without committing to a specific venue.
This abstraction confines the learning signal to user-level mobility patterns, shielding it from city-specific memorization and enabling few-shot transfer across cities.

\paragraph{Searcher.}
The searcher grounds $\hat{\mathcal{I}}$ into a concrete trajectory
through multi-step tool use.
It is equipped with user-related tools, a planning tool (i.e., the
frozen planner), and POI retrieval tools. Details are provided in Appendix A.4.
The searcher first retrieves relevant user historical trajectories and calls the planner to obtain $\hat{\mathcal{I}}$.
For each item $\hat{z}_m$, it queries POI retrieval tools to obtain
candidates $\mathcal{V}_m$, selects $\hat{p}_m\in\mathcal{V}_m$ by
jointly considering preference, visit history, and spatial proximity,
and records the committed check-in in a \texttt{<trail\_point>} block.

\subsection{Planner Optimization}
\label{sec:planner_optimization}

The planner first undergoes supervised fine-tuning on a synthesized
dataset \sftname to learn the structured itinerary output format, then
is refined with GRPO to optimize directly for itinerary quality.

\paragraph{Forward-Scan Matching and Reward Aggregation.}
Evaluating a predicted itinerary against a ground-truth trajectory
requires one-to-one, order-preserving matching.
Given a binary matching condition $B(m,n)$ and a local score $h(m,n)$,
we scan predicted items left-to-right: for each $m$ we advance a pointer
to find the earliest matched $n_m$ with $B(m,n_m)=1$, record
$s_m=h(m,n_m)$, and advance the pointer past $n_m$. If no such index exists, the predicted item is considered unmatched, and we set $n_m=\bot$ and $s_m=0$.
All rewards are then aggregated via an F1-style formula:
\begin{equation}
  \mathcal{F}(M,N,\{s_m\}) = \frac{2}{M+N}\sum_{m=1}^{M} s_m,
  \label{eq:f1}
\end{equation}
which penalizes both missing real check-ins (low $\sum s_m$) and
generating redundant items (large $M$).
For each reward below we specify only $B$ and $h$. The reward value is
always $\mathcal{F}(M,N,\{h(m,n_m)\cdot\mathbf{1}[n_m\neq\bot]\})$.

\paragraph{Planner Rewards.}
The \emph{temporal coverage reward} $r_{\mathrm{tp}}^{\mathrm{P}}$
encourages the planner to cover each real visit timestamp with a compact
time window:
\begin{equation}
  \begin{aligned}
    B_{\mathrm{tp}}^{\mathrm{P}}(m,n) &= \mathbf{1}[t_n^*\in\hat{\omega}_m],\\
    h_{\mathrm{tp}}^{\mathrm{P}}(m,n) &=
      \exp\!\Bigl(-\tfrac{\max(0,|\hat{\omega}_m|-\ell_{\max})}{\sigma_\ell}\Bigr),
  \end{aligned}
  \label{eq:rtp}
\end{equation}
where $|\hat{\omega}_m|=\hat{e}_m-\hat{b}_m$ and $\ell_{\max}$ is the
maximum tolerated window width.
The \emph{category coverage reward} $r_{\mathrm{cat}}^{\mathrm{P}}$
uses $B_{\mathrm{cat}}^{\mathrm{P}}(m,n)=\mathbf{1}[\hat{c}_m=c_n^*]$
with $h=1$, measuring pure category recall.
Because these two rewards are computed independently, an itinerary can
score well by predicting the right windows and right categories but
\emph{pairing them incorrectly}.
The \emph{spatiotemporal alignment reward} $r_{\mathrm{st}}^{\mathrm{P}}$
closes this gap by requiring both to match simultaneously:
\begin{equation}
  \begin{aligned}
    B_{\mathrm{st}}^{\mathrm{P}}(m,n) &= \mathbf{1}\bigl[\hat{c}_m=c_n^* \\
    &\qquad\wedge\, t_n^*\in[\hat{b}_m-\delta_{\mathrm{st}},\hat{e}_m+\delta_{\mathrm{st}}]\bigr],\\
    h_{\mathrm{st}}^{\mathrm{P}}(m,n) &=
      \max\Bigl(0, 1-\tfrac{d(t_n^*,\hat{\omega}_m)}{\delta_{\mathrm{st}}}\Bigr).
  \end{aligned}
  \label{eq:rst}
\end{equation}
where $d(t,[\hat{b},\hat{e}])=\max(0,\hat{b}-t,t-\hat{e})$ is the
temporal distance from $t$ to the window, and $\delta_{\mathrm{st}}$ is
the tolerance radius.
Soft scoring mitigates reward sparsity when predictions are close but
not exact.

\paragraph{Optimization Objective.}
The composite reward gates all three terms through a binary format
indicator $r_f^{\mathrm{P}}\in\{0,1\}$ that is zero whenever the output
lacks a parsable itinerary:
\begin{equation}
  R^{\mathrm{P}} = r_f^{\mathrm{P}}\bigl(
    \lambda_{\mathrm{tp}}r_{\mathrm{tp}}^{\mathrm{P}}
    +\lambda_{\mathrm{cat}}r_{\mathrm{cat}}^{\mathrm{P}}
    +\lambda_{\mathrm{st}}r_{\mathrm{st}}^{\mathrm{P}}\bigr).
  \label{eq:rp}
\end{equation}
For each context we sample $G$ rollouts, normalize rewards into
group advantages
$A_i^{\mathrm{P}}\!=\!(R^{\mathrm{P}}(o_i^{\mathrm{P}})\!-\!\mu_R^{\mathrm{P}})/
(\sigma_R^{\mathrm{P}}\!+\!\epsilon)$,
and maximize the clipped surrogate objective from GRPO:
\begin{equation}
  \begin{aligned}
  \mathcal{L}^{\mathrm{P}} = \mathbb{E}\Bigl[&\,
    \frac{1}{G}\sum_{i=1}^{G}
    \min\!\bigl(\rho_i A_i^{\mathrm{P}},\;
    \mathrm{clip}(\rho_i,1{\pm}\epsilon)\,A_i^{\mathrm{P}}\bigr) \\
    &-\beta\,D_{\mathrm{KL}}\!\bigl(
      \pi_{\theta_{\mathrm{P}}}\|\pi_{\mathrm{ref}}\bigr)\Bigr],
  \end{aligned}
  \label{eq:grpo}
\end{equation}
where $\rho_i=\pi_{\theta_{\mathrm{P}}}(o_i^{\mathrm{P}})/
\pi_{\mathrm{old}}(o_i^{\mathrm{P}})$.
Upon convergence, the planner is \emph{frozen} and registered as a
callable tool for the searcher.

\subsection{Searcher Optimization}
\label{sec:searcher_optimization}

The base model already possesses strong instruction-following and
tool-use capabilities, so we optimize the searcher directly with RL,
bypassing SFT warm-up.
The temporal reward reuses $B_{\mathrm{tp}}^{\mathrm{P}}$ from
Eq.~\eqref{eq:rtp} but scores timestamp precision via
$h_{\mathrm{tp}}^{\mathrm{S}}(m,n)=\exp(-|\hat{t}_m-t_n^*|/\sigma_t)$.
The POI reward uses
$B_{\mathrm{poi}}^{\mathrm{S}}(m,n)=\mathbf{1}[\hat{p}_m=p_n^*]$ with
$h=1$, awarding exact venue matches.
A format reward $r_f^{\mathrm{S}}$ checks valid tool-call syntax,
well-formed \texttt{<trail\_point>} blocks, and consistency between
inline records and the final JSON output.
The overall searcher reward is:
\begin{equation}
  R^{\mathrm{S}}=r_f^{\mathrm{S}}\bigl(
    \lambda_{\mathrm{tp}}^{\mathrm{S}}r_{\mathrm{tp}}^{\mathrm{S}}
    +\lambda_{\mathrm{poi}}^{\mathrm{S}}r_{\mathrm{poi}}^{\mathrm{S}}\bigr).
  \label{eq:rs}
\end{equation}

\begin{figure}[t]
  \centering
  \includegraphics[width=\linewidth, trim=0 1.13cm 0 0, clip]{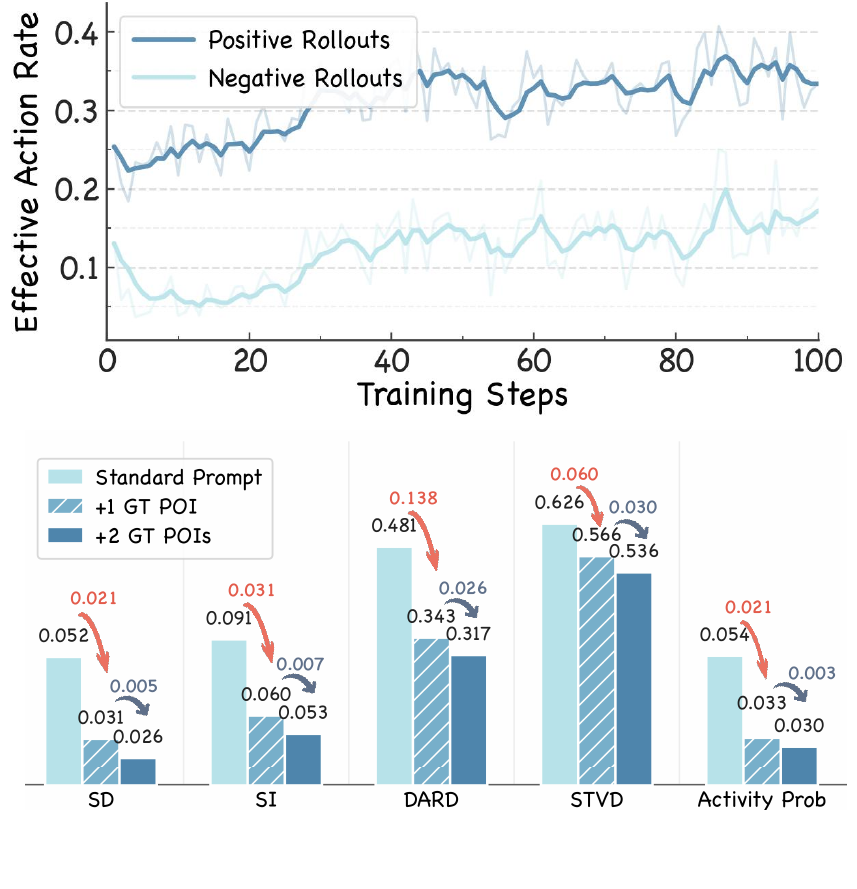}
  \caption{
  Diagnostic analysis of trajectory-level credit in mobility generation.
  \textbf{Top}: effective-action rates in positive- and negative-advantage
  rollouts under vanilla GRPO.
  \textbf{Bottom}: trajectory quality from the third POI onward after replacing
  the first one or two predicted POIs with ground-truth POIs. 
  }
  \label{fig:motivation}
\end{figure}

\subsubsection{Tool-Anchored Credit Policy Optimization}
\label{sec:tacpo}

A trajectory is assembled through a chain of discrete decisions---query
for candidates, compare options, and commit a check-in---where each
decision shapes subsequent retrieval contexts.
Standard GRPO spreads a single rollout-level advantage uniformly across
all tokens, overlooking differences in local effectiveness and
downstream influence across POI decisions.
As shown in Figure~\ref{fig:motivation}, effective and ineffective
actions occur in both positive- and negative-advantage rollouts, while
correcting early POIs substantially improves the quality of the
remaining trajectory.
Motivated by these observations, we propose
\emph{Tool-Anchored Credit Policy Optimization} (TACPO), which operates
in three steps: \emph{localize} the tokens responsible for each POI
decision, \emph{rescale} their advantages according to local
effectiveness, and \emph{up-weight} earlier decisions that anchor
subsequent search.

\paragraph{Action-Token Localization.}
\texttt{<trail\_point>} blocks partition the rollout into per-check-in
action spans $\{a_{i,m}\}$.
Within each span, the active token set $\mathcal{K}_{i,m}$ retains only
POI-reasoning tokens and leaf values inside \texttt{<tool\_call>}
blocks. Tool observations and fixed template tokens are masked out.
Gradient updates are thus confined to tokens that reflect deliberate
reasoning and selection.

\begin{table*}[!t]
\centering
\begingroup
\footnotesize
\setlength{\tabcolsep}{2.0pt}
\renewcommand{\arraystretch}{1.25}
\setlength{\aboverulesep}{0.2ex}
\setlength{\belowrulesep}{0.2ex}

\begin{adjustbox}{max width=\textwidth}
\begin{tabular}{@{}l*{15}{c}@{}}
\toprule
\multirow{2}{*}{\textbf{Model}}
& \multicolumn{5}{c}{\textbf{Melbourne}}
& \multicolumn{5}{c}{\textbf{Sydney}}
& \multicolumn{5}{c}{\textbf{Tokyo}} \\
\cmidrule(lr){2-6} \cmidrule(lr){7-11} \cmidrule(lr){12-16}
& \textbf{SD} & \textbf{SI} & \textbf{DARD} & \textbf{STVD} & \textbf{ActP}
& \textbf{SD} & \textbf{SI} & \textbf{DARD} & \textbf{STVD} & \textbf{ActP}
& \textbf{SD} & \textbf{SI} & \textbf{DARD} & \textbf{STVD} & \textbf{ActP} \\
\midrule

\rowcolor{gspo!10}\multicolumn{16}{c}{\textbf{Deep Learning Models}} \\
\midrule
DeepMove~\cite{deepmove} 
& 0.0614 & 0.1078 & 0.5635 & 0.7324 & 0.1568 
& 0.0752 & 0.0894 & 0.5486 & 0.7248 & 0.1415 
& 0.0858 & 0.1332 & 0.6415 & 0.7576 & 0.2325 \\

MoveSim~\cite{movesim} 
& 0.0468 & 0.0873 & 0.4921 & 0.7040 & 0.1125 
& 0.0630 & 0.0718 & 0.4743 & 0.6985 & 0.0987 
& 0.0684 & 0.1126 & 0.5772 & 0.7221 & 0.1964 \\

DiffTraj~\cite{difftraj} 
& 0.0252 & 0.0706 & 0.4415 & 0.6574 & 0.0788 
& 0.0436 & 0.0498 & 0.3924 & 0.6608 & 0.0534 
& 0.0506 & 0.0889 & 0.5318 & 0.6703 & 0.1685 \\

GeoGen~\cite{xu2026geogen} 
& 0.0268 & 0.0721 & 0.4297 & 0.6510 & 0.0741 
& 0.0451 & 0.0517 & 0.3839 & 0.6542 & 0.0496 
& 0.0523 & 0.0907 & 0.5164 & 0.6655 & 0.1607 \\
\midrule

\rowcolor{gspo!10}\multicolumn{16}{c}{\textbf{General Large Language Models}} \\
\midrule
DeepSeek-V3.2~\cite{deepseek} 
& 0.0254 & 0.0990 & 0.5005 & 0.6773 & 0.0909 
& 0.0485 & 0.0608 & 0.4311 & 0.6728 & 0.0591 
& 0.0277 & 0.1022 & 0.5660 & 0.6684 & 0.1770 \\

Qwen3.5-397B-A17B~\cite{qwen3.5} 
& \underline{0.0169} & \underline{0.0426} & \underline{0.3701} & \underline{0.5794} & \underline{0.0640} 
& 0.0336 & \underline{0.0392} & \underline{0.2999} & 0.5842 & \underline{0.0355} 
& \underline{0.0198} & \underline{0.0525} & \underline{0.4343} & \underline{0.5570} & 0.1136 \\

Qwen3.5-122B-A10B~\cite{qwen3.5} 
& 0.0343 & 0.0569 & 0.3784 & 0.5947 & 0.0720 
& 0.0352 & 0.0411 & 0.3036 & 0.5932 & 0.0407 
& 0.0377 & 0.0537 & 0.4668 & 0.5992 & 0.1174 \\

GPT-OSS-120B~\cite{gpt} 
& 0.0281 & 0.0795 & 0.4629 & 0.6465 & 0.1437 
& 0.0318 & 0.0481 & 0.4341 & 0.6360 & 0.1129 
& 0.0299 & 0.0650 & 0.5233 & 0.6342 & 0.1587 \\

GLM-4.7-Flash-31B~\cite{glm} 
& 0.0217 & 0.0689 & 0.4326 & 0.6523 & 0.0723 
& 0.0418 & 0.0467 & 0.3815 & 0.6573 & 0.0460 
& 0.0479 & 0.0854 & 0.5220 & 0.6576 & 0.1632 \\

Gemma-4-26B-A4B-it~\cite{gemma}
& 0.0654 & 0.0784 & 0.4824 & 0.6087 & 0.0811 
& 0.0374 & 0.0782 & 0.4305 & \underline{0.5822} & 0.0498 
& 0.0749 & 0.0743 & 0.5296 & 0.6127 & \underline{0.0912} \\

Qwen3.5-9B~\cite{qwen3.5} 
& 0.0354 & 0.0455 & 0.6487 & 0.6838 & 0.2237 
& 0.0546 & 0.0560 & 0.6278 & 0.6719 & 0.1798 
& 0.0617 & 0.0654 & 0.6565 & 0.6785 & 0.2639 \\
\midrule

\rowcolor{gspo!10}\multicolumn{16}{c}{\textbf{Mobility Generation Large Language Models}} \\
\midrule
LLMob~\cite{llmob} 
& 0.0271 & 0.0770 & 0.4486 & 0.6336 & 0.1365 
& \underline{0.0305} & 0.0462 & 0.4149 & 0.6233 & 0.1055 
& 0.0287 & 0.0633 & 0.5097 & 0.6228 & 0.1517 \\

LLM-Move~\cite{llmmove} 
& 0.0273 & 0.0762 & 0.4501 & 0.6340 & 0.1358 
& 0.0308 & 0.0459 & 0.4176 & 0.6250 & 0.1051 
& 0.0289 & 0.0626 & 0.5124 & 0.6235 & 0.1505 \\

CoPB~\cite{copb} 
& 0.0283 & 0.0802 & 0.4651 & 0.6475 & 0.1434 
& 0.0321 & 0.0486 & 0.4328 & 0.6368 & 0.1120 
& 0.0301 & 0.0658 & 0.5246 & 0.6366 & 0.1580 \\

LLM-ZS~\cite{llmzs} 
& 0.0303 & 0.0846 & 0.4872 & 0.6624 & 0.1545 
& 0.0342 & 0.0514 & 0.4549 & 0.6545 & 0.1210 
& 0.0320 & 0.0703 & 0.5477 & 0.6536 & 0.1699 \\
\midrule

\rowcolor{mygreen!10}
\textbf{\name~(Ours)}
& \textbf{0.0157} & \textbf{0.0368} & \textbf{0.3128} & \textbf{0.5451} & \textbf{0.0456} 
& \textbf{0.0188} & \textbf{0.0241} & \textbf{0.2674} & \textbf{0.5320} & \textbf{0.0318} 
& \textbf{0.0174} & \textbf{0.0508} & \textbf{0.3619} & \textbf{0.4972} & \textbf{0.0653} \\
\bottomrule
\end{tabular}
\end{adjustbox}
\endgroup

\caption{Main results on held-out cities from Massive-STEPS. We report JSD between generated and real trajectories over five statistics. Best and second-best results are highlighted in \textbf{bold} and \underline{underline}, respectively.}
\label{tab:main_results}
\end{table*}

\paragraph{Effectiveness-Aware Rescaling.}
We apply $B_{\mathrm{poi}}^{\mathrm{S}}$ to obtain an effectiveness
indicator $e_{i,m}=\mathbf{1}[n_{i,m}^{\mathrm{poi}}\neq\bot]$ for
each action, then rescale the group advantage asymmetrically:
\begin{equation}
  \bar{A}_{i,m} =
  \begin{cases}
    \eta_{+} A_i^{\mathrm{S}}, &
      e_{i,m}=1,\; A_i^{\mathrm{S}}<0,\\[3pt]
    \eta_{-} A_i^{\mathrm{S}}, &
      e_{i,m}=0,\; A_i^{\mathrm{S}}>0,\\[3pt]
    A_i^{\mathrm{S}}, & \text{otherwise,}
  \end{cases}
  \label{eq:eff}
\end{equation}
where $\eta_{+},\eta_{-}\in[0,1]$.
This prevents penalizing a locally correct selection for a globally
poor rollout, and limits the credit given to a lucky guess within
an otherwise strong trajectory.

\paragraph{Position-Aware Rescaling.}
Early selections anchor the spatial neighborhood for all subsequent
retrieval steps, so errors compound along the trajectory.
We assign decaying weights via:
\begin{equation}
  \zeta_m = 1 + \zeta_{\max} \times
    \max\Bigl(0, 1-\bigl(\tfrac{m-1}{K}\bigr)^{\!2}\Bigr),
  \label{eq:pos}
\end{equation}
where $\zeta_{\max}>0$ is the boost for the first decision and $K$
controls the decay rate.
The final TACPO advantage for each active token
$k\in\mathcal{K}_{i,m}$ is:
\begin{equation}
  A_{i,k}^{\mathrm{TACPO}} = \zeta_m\,\bar{A}_{i,m}.
  \label{eq:tacpo}
\end{equation}
The resulting $A_{i,k}^{\mathrm{TACPO}}$ replaces the rollout-level advantage in Eq.~\eqref{eq:grpo}. Tokens outside $\bigcup_m\mathcal{K}_{i,m}$ are masked out.

\section{Experiments}
\subsection{Experimental Setup}
\label{sec:exp_setup}

\paragraph{Implementation Details.}
We construct the training corpus from $10$ cities in Massive-STEPS~\cite{massive} and use Qwen3.5-397B-A17B as the teacher model to synthesize $58$K reasoning trajectories for supervised fine-tuning. The planner is initialized from Qwen3-4B-Thinking-2507~\cite{qwen3}, trained with LLaMA-Factory~\cite{llamafactory}, and further optimized with GRPO. The searcher is initialized from Qwen3-4B-Instruct-2507 and optimized with TACPO on VeRL~\cite{verl} to ground coarse itineraries through tool interactions. The implementation code is provided in the supplementary material. Data construction and hyperparameter settings are provided in Appendix A.2 and Appendix A.3, respectively.

\paragraph{Evaluation.}
We evaluate on three held-out cities from Massive-STEPS, namely Melbourne, Sydney, and Tokyo, covering $2{,}150$ users and $4{,}700$ test trajectories. Their official training splits are used only to build the non-parametric retrieval database and provide temporally prior user histories, which are available to all tool-augmented baselines. We report results averaged over three random seeds. For all LLM-based methods, we use a temperature of $0.6$, top-$p$ of $1.0$, top-$k$ of $-1$, and at most $30$ tool-call rounds during evaluation. Following prior work~\cite{llmob,cams}, we evaluate the Jensen--Shannon Divergence (JSD) between generated and real trajectories over five statistics: Step Distance (SD), Step Interval (SI), Daily Activity Routine Distribution (DARD), Spatiotemporal Visits Distribution (STVD), and Activity Probability (ActP). Lower values indicate better distributional fidelity. Details of these metrics are provided in Appendix A.5.

\paragraph{Baselines.}
Our baselines fall into three categories. (i) \emph{Deep learning models.} Since these models rely on fitting city-specific trajectories, we train them separately on the training split of each city and evaluate them on the test set. (ii) \emph{General LLMs.} We evaluate general LLMs under a unified prompting protocol and a tool set that contains the same user-related tools and POI retrieval tools as \name. (iii) \emph{Mobility generation LLMs.} To faithfully reproduce these methods, we follow the prompting templates and tool sets provided in official implementations. We use GPT-OSS-120B~\cite{gpt} as the backbone for all mobility LLMs. To ensure fairness, all LLM-based baselines and \name are given access to the same external information, including user profiles, historical trajectories, and POI information.

\subsection{Main Results}
Table~\ref{tab:main_results} reports the main results on three held-out cities. Overall, \name achieves the best average performance across all cities and metrics, reducing the average JSD by $16.59\%$ compared with the second-best baseline. On SD and SI, \name shows strong performance, indicating that it can effectively model users' travel range and temporal rhythm. The improvements on DARD and STVD further suggest that \name can infer users' activity intentions and reproduce their daily spatiotemporal routines. In addition, the gains on ActP show that \name better captures users' activity choices. These results demonstrate that \name learns transferable mobility patterns from multi-city data and generates high-fidelity trajectories in new cities from spatial, temporal, and behavioral perspectives.

\paragraph{Comparison to Deep Learning Models.}
Deep learning models need to be fitted to each city before evaluation, and therefore cannot directly perform cross-city inference. Their performance is sensitive to the amount of training trajectories. This limitation is especially evident on Tokyo, where the training data are relatively sparse. Compared with the strongest deep learning baseline, \name reduces the average JSD by $33.2\%$ on Tokyo. Across all cities, \name further reduces the average JSD by $28.1\%$ over the best deep learning model. These results demonstrate the advantage of \name in data-sparse scenarios, where transferable mobility knowledge learned from multiple cities is more effective than fitting a city-specific model with limited observations.

\paragraph{Comparison to General LLMs and Mobility Generation LLMs.}
\name achieves superior performance with only two 4B policies, while several general LLM baselines contain hundreds of billions of parameters. Moreover, \name consistently outperforms mobility generation methods built upon the larger GPT-OSS-120B backbone. These results suggest that general reasoning alone is insufficient for robust mobility generation, but instead requires transferable user behavior patterns learned from large-scale multi-city trajectories, particularly under cross-city settings.

\begin{table}[t]
\centering
\begingroup
\small
\setlength{\tabcolsep}{5pt}
\begin{tabular}{lccccc}
\toprule
\textbf{Variant} & \textbf{SD} & \textbf{SI} & \textbf{DARD} & \textbf{STVD} & \textbf{ActP} \\
\midrule
r/ planner  & 0.0408 & 0.0871 & 0.5111 & 0.6789 & 0.1427 \\
r/ searcher & 0.0311 & 0.0414 & 0.4365 & 0.6013 & 0.0722 \\
w/o Hierarchy & 0.0214 & 0.0460 & 0.3782 & 0.5712 & 0.0644 \\
\midrule
\rowcolor{mygreen!10}
\name & \textbf{0.0173} & \textbf{0.0372} & \textbf{0.3140} & \textbf{0.5248} & \textbf{0.0476} \\
\bottomrule
\end{tabular}
\endgroup
\caption{Ablation results averaged over three held-out cities.}
\label{tab:ablation}
\end{table}

\subsection{Ablation Study}
\label{sec:ablation}

In this section, we conduct ablations on the hierarchical agent design, planner reward design, and TACPO components. We report the average results across three cities.

\paragraph{Effect of Hierarchical Agent Design.}
We first study the effect of each agent in the proposed hierarchy. In \textit{r/ planner}, we replace the trained planner with Qwen3-4B-Thinking-2507. In \textit{r/ searcher}, we replace the trained searcher with Qwen3-4B-Instruct-2507. We also ablate the multi-agent architecture with \textit{w/o Hierarchy}, where a single Qwen3-8B model is trained end-to-end with SFT and TACPO under the same reward to produce both the itinerary and the trajectory.

As shown in Table~\ref{tab:ablation}, the performance degradation is substantial when the planner is replaced, suggesting that high-level intent inference and routine planning are critical. Replacing the searcher also hurts performance, especially on spatial and transition-related metrics, indicating that POI grounding is essential for converting itineraries into realistic trajectories.
Although \textit{w/o Hierarchy} is trained with the full training strategy, it still performs worse than \name. This indicates that the performance gain does not simply come from supervision or RL optimization, but also from the hierarchical decomposition itself.

\begin{table}[t]
\centering
\begingroup
\small
\setlength{\tabcolsep}{5pt}
\begin{tabular}{lccccc}
\toprule
\textbf{Variant} & \textbf{SD} & \textbf{SI} & \textbf{DARD} & \textbf{STVD} & \textbf{ActP} \\
\midrule
w/o $r_{\mathrm{tp}}^{P}$ & 0.0196 & 0.0407 & 0.3314 & 0.5392 & 0.0508 \\
w/o $r_{\mathrm{cat}}^{P}$ & 0.0231 & 0.0382 & 0.3666 & 0.5520 & 0.0571 \\
w/o $r_{\mathrm{st}}^{P}$ & 0.0283 & 0.0396 & 0.4092 & 0.6155 & 0.0985 \\
\midrule
\rowcolor{mygreen!10}
\name & \textbf{0.0173} & \textbf{0.0372} & \textbf{0.3140} & \textbf{0.5248} & \textbf{0.0476} \\
\bottomrule
\end{tabular}
\endgroup
\caption{Ablation results of planner reward components averaged over three held-out cities.}
\label{tab:planner_reward_ablation}
\end{table}

\paragraph{Effect of Planner Reward Design.}
We further analyze the contribution of each planner reward component in Table~\ref{tab:planner_reward_ablation}. Without $r_{\mathrm{tp}}^{P}$, the model shows clear degradation on SI, indicating that accurate time-window planning is important for preserving temporal rhythm. Without $r_{\mathrm{cat}}^{P}$, the model suffers larger drops on DARD, suggesting that category coverage is crucial for capturing activity intentions and transition tendencies. The most significant degradation occurs when removing $r_{\mathrm{st}}^{P}$. This indicates that matching time and activity separately is insufficient. The planner must assign the right activity to the right time window so that the searcher can generate trajectories with coherent daily routines and realistic spatiotemporal transitions.

\begin{table}[t]
\centering
\begingroup
\small
\setlength{\tabcolsep}{3.7pt}
\begin{tabular}{lccccc}
\toprule
\textbf{Variant} & \textbf{SD} & \textbf{SI} & \textbf{DARD} & \textbf{STVD} & \textbf{ActP} \\
\midrule
Qwen3-4B-Instruct & 0.0311 & 0.0414 & 0.4365 & 0.6013 & 0.0722 \\
+GRPO & 0.0269 & 0.0392 & 0.3743 & 0.5707 & 0.0582 \\
+TACPO w/o PA & 0.0189 & 0.0376 & 0.3361 & 0.5396 & 0.0502 \\
+TACPO w/o EA & 0.0196 & 0.0380 & 0.3282 & 0.5552 & 0.0514 \\
\midrule
\rowcolor{mygreen!10}
\name & \textbf{0.0173} & \textbf{0.0372} & \textbf{0.3140} & \textbf{0.5248} & \textbf{0.0476} \\
\bottomrule
\end{tabular}
\endgroup
\caption{Ablation results of TACPO components averaged over three held-out cities.}
\label{tab:tacpo_ablation}
\end{table}

\begin{figure}[!t]
  \centering
  \includegraphics[width=\linewidth]{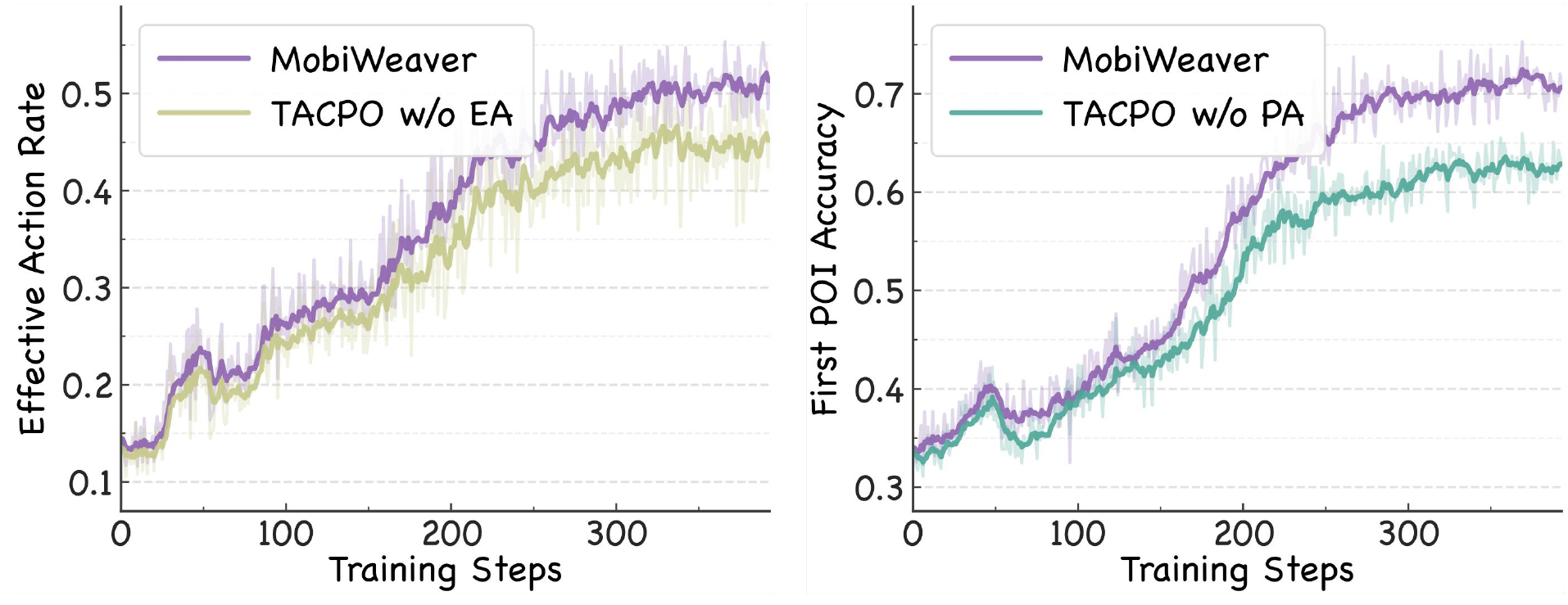}
  \caption{Training dynamics of TACPO rescaling mechanisms.}
\label{fig:tacpo_training}
\end{figure}

\paragraph{Effect of TACPO Components.}
We further ablate the two credit-aware mechanisms in TACPO. Starting from Qwen3-4B-Instruct-2507, \textit{+GRPO} applies vanilla GRPO with the same searcher reward. \textit{+TACPO w/o PA} removes the position-aware rescaling, while \textit{+TACPO w/o EA} removes the effectiveness-aware rescaling. As shown in Table~\ref{tab:tacpo_ablation}, vanilla GRPO improves over the base model on all metrics, showing that our reward design provides a useful learning signal. Adding either TACPO component further improves performance, indicating that action-level credit assignment helps the model identify which decisions actually contribute to realistic trajectory construction.

To further understand the role of the two rescaling mechanisms, we track the training dynamics in Figure~\ref{fig:tacpo_training}. For effectiveness-aware rescaling, \name achieves a higher effective action rate than \textit{TACPO w/o EA} during training. This shows that effectiveness-aware rescaling suppresses ineffective actions by assigning higher credit to decisions that contribute to trajectory construction. For position-aware rescaling, \name achieves better first POI accuracy than \textit{TACPO w/o PA}, indicating that position-aware rescaling helps calibrate the credit of early decisions.

\subsection{Mobility Generation Analysis}
\label{sec:mobility_generation_analysis}

To further examine whether \name captures realistic mobility patterns beyond numerical metrics, we conduct a qualitative analysis of population-level generated trajectories. Specifically, we visualize the generated POI visit distribution and OD demand distribution, and compare them with the ground-truth trajectories in held-out cities. We additionally provide detailed individual-level generation cases in Appendix B.2.

\begin{figure}[!t]
  \centering
  \includegraphics[width=\linewidth]{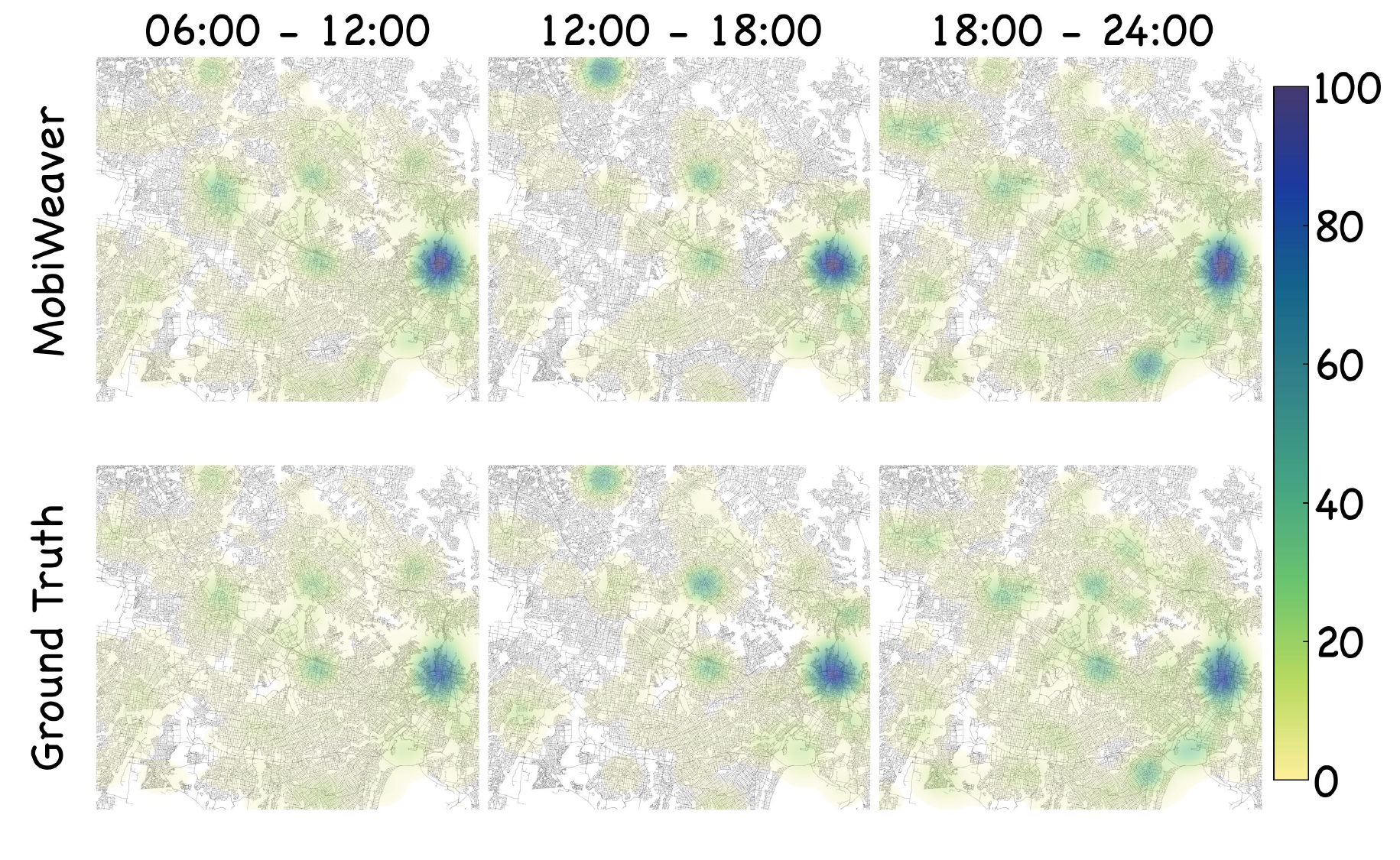}
  \caption{POI visit heatmaps in Sydney across different time periods.}
    \label{fig:poi_heatmap}
\end{figure}

\paragraph{POI Visit Patterns.}
We aggregate POI visits in Sydney within three time periods and visualize per-period normalized visit density as heatmaps. As shown in Figure~\ref{fig:poi_heatmap}, \name closely matches the ground-truth across different times of day. The major high-density regions are consistently recovered, and the relative intensity of visits in central and peripheral areas is also well preserved. More importantly, the temporal evolution of visit hotspots closely tracks real trajectories, indicating that \name captures temporal dynamics rather than merely a static spatial prior. These results show that \name can generate population-level mobility patterns that align with real urban activity rhythms.

\begin{figure}[!t]
  \centering
  \includegraphics[width=\linewidth]{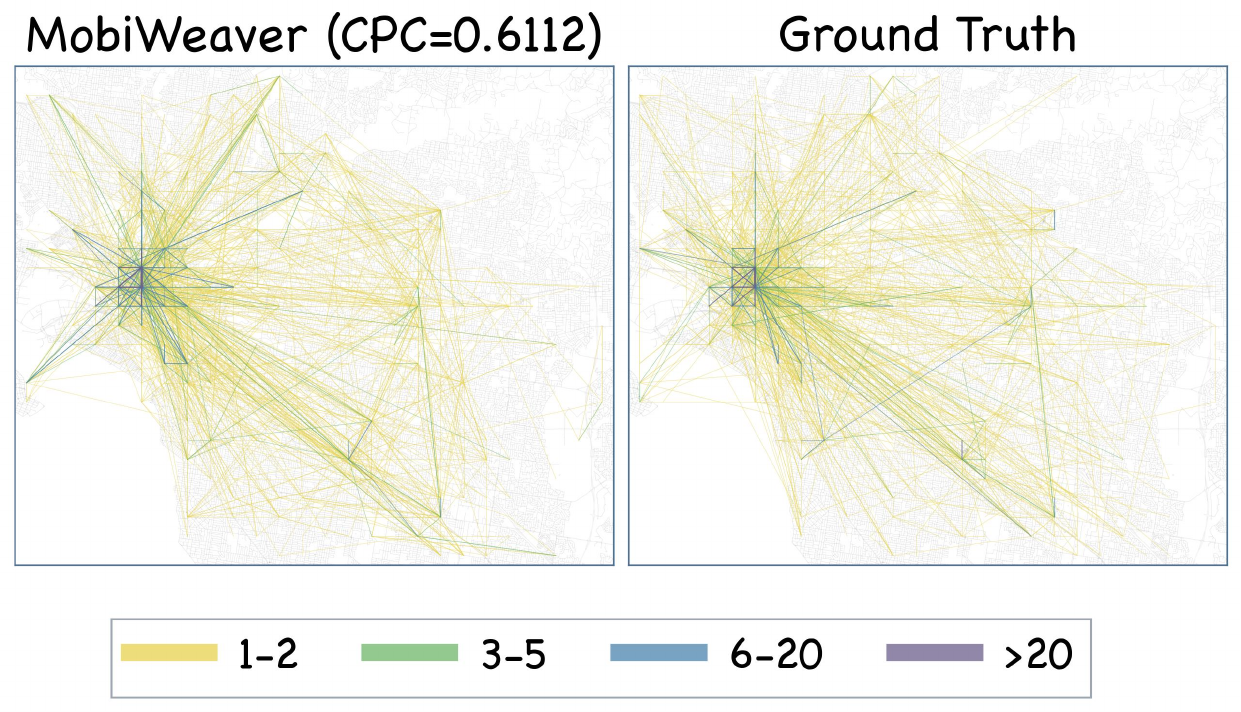}
  \caption{OD demand distributions in Melbourne.}
    \label{fig:od_flow}
\end{figure}

\paragraph{OD Transition Patterns.}
We further analyze whether \name can reproduce user transition patterns in Melbourne. We aggregate consecutive POI visits into origin-destination flows and visualize the OD demands of generated and real trajectories. As shown in Figure~\ref{fig:od_flow}, the OD flows generated by \name are consistent with the ground truth. The model recovers the main mobility corridors and preserves the concentration of high-demand transitions around major activity regions. The distribution of short-range and long-range flows also closely matches the ground truth. To quantitatively assess the agreement between generated and real OD structures, we compute the Common Part of Commuters (CPC) metric~\cite{luca2021survey}, which measures the overlap between generated and observed mobility flows. The CPC results provide additional evidence that \name can generate high-fidelity trajectories in the transferred city without updating model parameters.

\section{Related Work}
\label{sec:related_work}

\paragraph{Generative Models.}
Early mobility generators describe human movement with interpretable rules, such as exploration, preferential return, and activity scheduling~\cite{timegeo}. Recent neural methods instead learn to synthesize trajectories from observed mobility distributions, including adversarial and diffusion-based models~\cite{movesim,difftraj,wang2025gtg,li2026cross}. Extensions further incorporate demographic signals or aggregate urban statistics~\cite{xu2026geogen}. Although effective at matching city-level patterns, these models rely on sufficient observations and are difficult to transfer across cities without retraining. In addition, they are mostly conditioned on structured variables, making it hard to represent rich natural-language user profiles.

\paragraph{Large Language Models.}
LLMs bring semantic reasoning ability to mobility generation. Existing studies use LLMs to infer user intentions and daily routines from serialized user profiles and historical behaviors~\cite{mobagent,llmob}. Other methods further incorporate environmental context for generation, such as census variables and social events~\cite{amin2025generating,ellmob}. To reduce hallucinated POIs, LLM-based generators typically introduce urban knowledge modules or spatial embedding modules~\cite{han2025bridging,yang2025hygmap,cheng2025poi,zhang2024veccity,ma2026seeking} to learn city POI information and road-network structures, mapping abstract activities to real urban space~\cite{cams,unimob}. However, these methods jointly model intention inference and POI grounding, which may cause optimization interference. Their spatial modules are also city-dependent and require additional adaptation when deployed in a new city.

\paragraph{Agentic Models.}
Agentic models~\cite{xiong2026skillpyramid,xiong2026janus,zhang2026see} allow LLMs to retrieve city-specific spatial knowledge from external tools during inference~\citep{copb,gatsim,mcp}. Since urban knowledge no longer needs to be stored in model parameters, they can transfer across cities at low cost by replacing the city database or retrieval interface. Such agents can be further optimized with vanilla GRPO to improve generation quality~\cite{jia2026re3cap}. However, vanilla GRPO provides only coarse rollout-level learning signals, which can introduce noisy credit assignment and destabilize training~\cite{feng2026group}. In contrast, \name decouples the optimization objectives of mobility generation and performs action-level credit assignment to reduce training noise and improve optimization stability.

\section{Conclusion}
This paper presents \name, a hierarchical multi-agent framework for cross-city mobility generation. By decoupling coarse itinerary planning from tool-augmented POI search, \name mitigates gradient conflicts between high-level intent reasoning and low-level POI grounding. To stabilize agentic RL training, we further introduce TACPO, which localizes POI-related action tokens and applies action-level credit assignment according to action effectiveness and sequential position. Experiments on three held-out cities demonstrate that \name achieves the best performance across SD, SI, DARD, STVD, and ActP. Ablation studies and mobility generation analysis further support the effectiveness of both the hierarchical design and TACPO in generating realistic cross-city mobility trajectories.

\section*{Acknowledgments}
This work is supported by the National Natural Science Foundation of China (No. 72625015, 725B2004, 72242101), and the Science and Technology Development Fund Macau SAR (0052/2023/RIA1).

\bibliography{aaai2027}

\section{A. Implementation Details}
\label{sec:app_implementation_details}

\subsection{A.1 Details of Benchmark}
\label{sec:dataset_details}

Massive-STEPS~\cite{massive} is a large-scale POI check-in benchmark built from the Semantic Trails dataset and enriched with Foursquare Open Source Places metadata. It contains real-world user trajectories from $15$ geographically diverse cities across $10$ countries, spanning a total of $24$ months. Each trajectory is represented as an ordered sequence of check-ins with timestamps, POI identifiers, categories, and geographic metadata such as coordinates, POI names, and addresses. The released subsets contain $80299$ users and $950809$ trajectories. In our experiments, we use Melbourne, Sydney, and Tokyo as three out-of-domain cities for evaluation, and follow the official dataset splits shown in Table~\ref{tab:ood_city_splits}.

\begin{table}[t]
\centering
\small
\setlength{\tabcolsep}{6pt}
\begin{tabular}{lccccc}
\toprule
City & Users & Trails  & Train & Val & Test \\
\midrule
Melbourne & 646 & 7864  & 5504 & 787 & 1573 \\
Sydney & 740 & 10148 & 7103 & 1015 & 2030 \\
Tokyo & 764 & 5482 & 3836 & 549 & 1097 \\
\bottomrule
\end{tabular}
\caption{Official splits of the out-of-domain evaluation cities in Massive-STEPS.}
\label{tab:ood_city_splits}
\end{table}

\begin{figure}[!t]
  \centering
  \includegraphics[width=\linewidth]{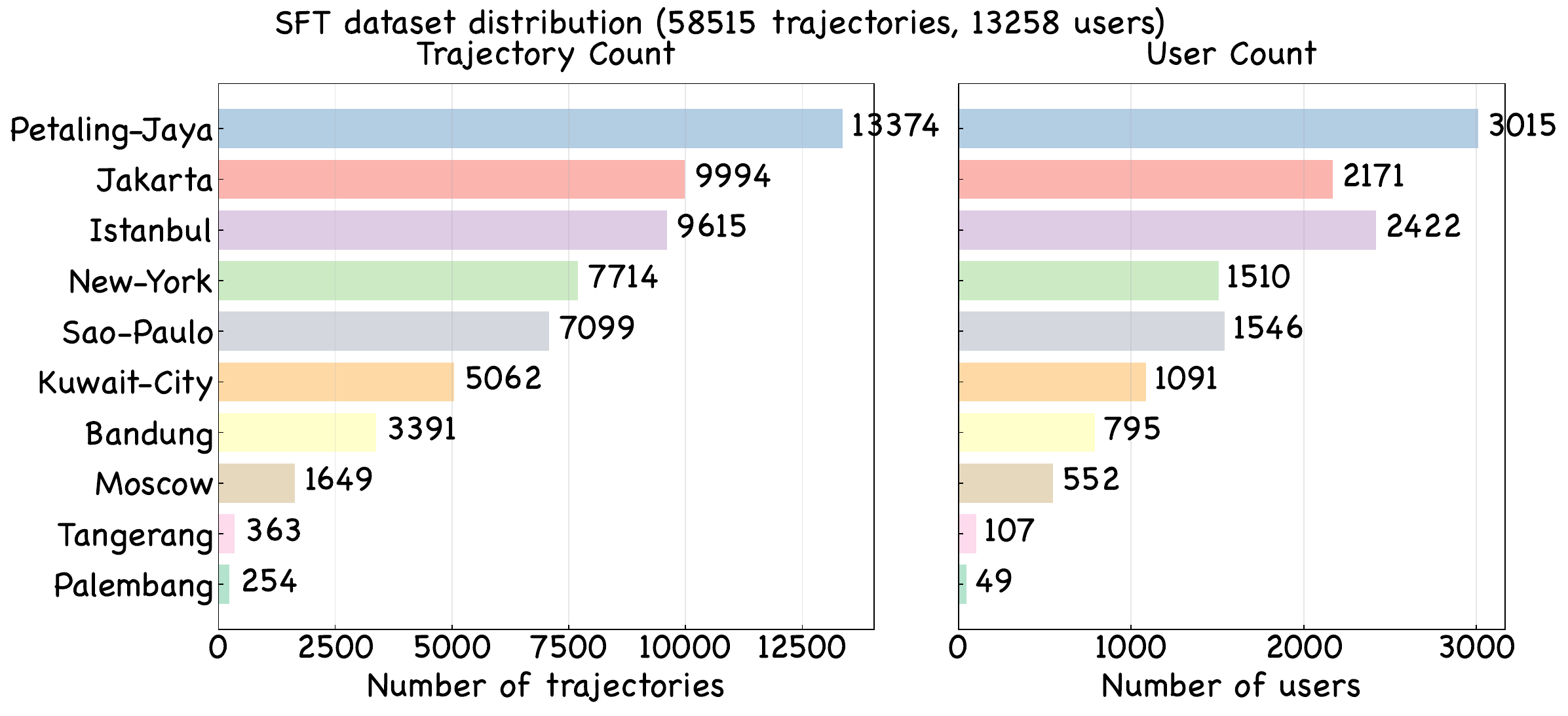}
  \vspace{-0.3cm}
  \caption{Data distribution of \sftname.}
  \label{fig:sft_data_distribution}
\end{figure}

\begin{table}[!t]
\centering
\begingroup
\small
\setlength{\tabcolsep}{4pt}
\renewcommand{\arraystretch}{1.08}
\begin{tabularx}{\columnwidth}{@{}Xc@{}}
\toprule
\textbf{Hyperparameter} & \textbf{Value} \\
\midrule
\multicolumn{2}{@{}l}{\textit{Planner SFT}} \\
\addlinespace[1pt]
Epochs & 3.0 \\
Micro batch size & 4 \\
Gradient accumulation & 1 \\
Learning rate & $1 \times 10^{-5}$ \\
Warmup ratio & 0.1 \\
LR scheduler & Cosine \\
GPUs & $4 \times \texttt{H200}$ \\
Training time (h) & 6.33 \\
\midrule
\multicolumn{2}{@{}l}{\textit{Planner RL}} \\
\addlinespace[1pt]
Epochs & 2.0 \\
Train batch size & 128 \\
Rollout sampling number $G$ & 8 \\
Rollout temperature & 1.0 \\
Learning rate & $1 \times 10^{-6}$ \\
Warmup ratio & 0.03 \\
KL coefficient $\beta$ & 0.001 \\
Max prompt length & 3072 \\
Max response length & 2048 \\
Temporal reward weight $\lambda_{\mathrm{tp}}^{P}$ & 0.2 \\
Spatial reward weight $\lambda_{\mathrm{cat}}^{P}$ & 0.2 \\
Spatiotemporal reward weight $\lambda_{\mathrm{st}}^{P}$ & 0.6 \\
Tolerated window length $\ell_{max}$ & 30.0 \\
Window penalty scale $\sigma_{\ell}$ & 15.0 \\
Temporal tolerance $\delta_{\mathrm{st}}$ & 15.0 \\
GPUs & $4 \times \texttt{H200}$ \\
Training time (h) & 28.07 \\
\bottomrule
\end{tabularx}
\endgroup
\begin{center}
\caption{Planner hyperparameters for SFT warm-up and GRPO training.}
\label{tab-planner-hparams}
\vspace{-0.3cm}
\end{center}
\end{table}

\begin{table}[!t]
\centering
\begingroup
\small
\setlength{\tabcolsep}{4pt}
\renewcommand{\arraystretch}{1.08}
\begin{tabularx}{\columnwidth}{@{}Xc@{}}
\toprule
\textbf{Hyperparameter} & \textbf{Value} \\
\midrule
\multicolumn{2}{@{}l}{\textit{Searcher RL}} \\
\addlinespace[1pt]
Epochs & 1.0 \\
Train batch size & 128 \\
Rollout sampling number $G$ & 8 \\
Rollout temperature & 1.0 \\
Learning rate & $1 \times 10^{-6}$ \\
Warmup ratio & 0.03 \\
KL coefficient $\beta$ & 0.001 \\
Max prompt length & 3072 \\
Max response length & 12288 \\
Temporal reward weight $\lambda_{\mathrm{tp}}^{\mathrm{S}}$ & 0.2 \\
Spatial reward weight $\lambda_{\mathrm{poi}}^{\mathrm{S}}$ & 0.8 \\
Timestamp penalty scale $\sigma_t$ & 10.0 \\
Useful-action penalty scale $\eta_{+}$ & 0.0 \\
Ineffective-action reward scale $\eta_{-}$ & 0.6 \\
Initial position weight $\zeta_{\max}$ & 0.2 \\
Decay horizon $K$ & 4 \\
Maximum tool calls & 30 \\
GPUs & $8 \times \texttt{H200}$ \\
Training time (h) & 65.85 \\
\bottomrule
\end{tabularx}
\endgroup
\begin{center}
\caption{Searcher hyperparameters for TACPO training.}
\label{tab-searcher-hparams}
\vspace{-0.5cm}
\end{center}
\end{table}

\subsection{A.2 Training Data Construction}
\label{sec:app_training_data_construction}

In this section, we describe our training data construction procedure. The resulting data and database will be made publicly available in the near future.

\begin{table*}[!t]
\centering
\begingroup
\footnotesize
\setlength{\tabcolsep}{4pt}
\renewcommand{\arraystretch}{1.12}
\begin{tabularx}{\textwidth}{@{}p{0.36\textwidth}X@{}}
\toprule
\textbf{Profile field} & \textbf{Value format / candidate values} \\
\midrule
\multicolumn{2}{@{}l}{\textit{Basic social attributes}} \\
\addlinespace[1pt]
\texttt{persona}
& One of \{Student, Office worker, Freelancer, Visitor, Night-shift worker, Service industry worker, Field technician, Family caregiver\}. \\
\texttt{family\_income\_level}
& One of \{Low, Middle, Upper Middle, High\}. \\
\texttt{age\_group}
& One of \{$\leq$18, 18--24, 24--35, 35+\}. \\
\midrule
\multicolumn{2}{@{}l}{\textit{Travel patterns}} \\
\addlinespace[1pt]
\texttt{weekdays\_travel\_distance}
& Discretized weekday travel distance in km: \{$\leq$1, 1--4, 4--10, 10--20, 20--40\}. \\
\texttt{weekends\_travel\_distance}
& Discretized weekend travel distance in km: \{$\leq$1, 1--4, 4--10, 10--20, 20--40\}. \\
\texttt{weekdays\_active\_window}
& Weekday active-time boundary in 24-hour format \texttt{[start\_time, end\_time]} \\
\texttt{weekends\_active\_window}
& Weekend active-time boundary in the same format as above. \\
\texttt{weekdays\_avg\_active\_hours}
& Mean weekday active duration in hours, rounded to one decimal place. \\
\texttt{weekends\_avg\_active\_hours}
& Mean weekend active duration in hours, rounded to one decimal place. \\
\texttt{commuting\_regularity}
& One of \{Fixed, Semi-fixed, Flexible\}. \\
\texttt{leisure\_category\_preferences}
& Multi-select leisure-related POI categories. \\
\texttt{leisure\_time\_preference}\newline\hspace*{0.8em}\texttt{day\_of\_week}
& One of \{Primarily weekdays, Primarily weekends, Balanced\}. \\
\texttt{leisure\_time\_preference}\newline\hspace*{0.8em}\texttt{time\_of\_day}
& Multi-select from \{Morning, Daytime, Evening, Nighttime\}. \\
\texttt{frequently\_visited\_locations}
& POIs that repeatedly appear in the user's historical trajectories. \\
\bottomrule
\end{tabularx}
\endgroup
\caption{Schema of the synthesized user profile used for constructing training examples.}
\label{tab:profile_schema}
\end{table*}

\paragraph{Profile Synthesis.}
Massive-STEPS does not natively provide user profiles, so we first synthesize a profile for each user before constructing training examples. Following previous work~\cite{llmob,mobagent}, for each user, we select the earliest five historical trajectories in the training split as evidence for profile synthesis. We further ensure that the dates of these selected trajectories are earlier than those of the trajectories in the test split, preventing any exposure of future or target trajectories to be predicted. We then prompt the teacher model to analyze the selected trajectories, infer the user's mobility habits, and fill the predefined profile fields. To improve profile stability, the teacher generates five candidate profiles for the same user. We take a field-level majority vote and select the run that agrees with the majority on the most fields as the final profile. The profile schema is summarized in Table~\ref{tab:profile_schema}. These profiles summarize users' long-term mobility regularities while ensuring that no target trajectories to be predicted are exposed. The same synthesis protocol is applied to both training and evaluation users.

\paragraph{SFT Data Synthesis.}
To provide the planner with an initial training signal and enable it to extract travel intent from user context, we use Qwen3.5-397B-A17B as the teacher model to synthesize reasoning trajectories that map each user context to a coarse itinerary. We apply rejection sampling to filter the synthesized samples. Specifically, an LLM-as-Judge evaluates whether the predicted itinerary is reasonable and whether the reasoning process is logically coherent and well grounded in the user context. For each user context, the teacher is allowed up to five sampling attempts. The sample is discarded if none of the attempts passes both criteria. This process finally produces \sftname for planner training, and its data distribution is shown in Figure~\ref{fig:sft_data_distribution}.

\paragraph{RL Data Construction.}
We build the reinforcement learning corpus from the remaining samples. We exclude all samples that have already been selected into the \sftname to avoid overlap. We also remove samples that fail more than five synthesis attempts during SFT data construction, since these cases indicate that even the teacher model struggles to produce a reliable reasoning process for reaching the target itinerary. Such samples are likely to be overly difficult for our model and may introduce noisy learning signals. The remaining samples are collected as \rlname, which is used for reinforcement learning of both the planner and the searcher.

\begin{table*}[t]
\centering
\small
\setlength{\tabcolsep}{4pt}
\renewcommand{\arraystretch}{1.12}
\begin{tabular}{p{0.23\textwidth}p{0.27\textwidth}p{0.42\textwidth}}
\toprule
\textbf{Tool} & \textbf{Key inputs} & \textbf{Usage} \\
\midrule
\multicolumn{3}{@{}l}{\textit{User-related tools}} \\
\midrule
\texttt{get\_user\_profile} &
\texttt{user\_id} &
Loads the structured mobility profile of the target user.\\

\texttt{get\_nearest\_dates} &
\texttt{user\_id}, \texttt{target\_date} &
Returns the ten nearest historical dates before the target date. Each date is summarized by travel distance, active time range, and number of visited points. A same-weekday date is included when available. \\

\texttt{get\_user\_trails\_by\_dates} &
\texttt{user\_id}, \texttt{dates} &
Reconstructs the full historical trails of the target user on selected dates.  \\
\midrule
\multicolumn{3}{@{}l}{\textit{Planning tool}} \\
\midrule
\texttt{get\_plan} &
\texttt{user\_id}, \texttt{ref\_dates}, \texttt{target\_date} &
Calls the planner to predict a coarse mobility plan for the target day. The plan provides time windows and POI categories for guiding the search process. \\
\midrule
\multicolumn{3}{@{}l}{\textit{POI retrieval tools}} \\
\midrule
\texttt{search\_poi\_by\_user} &
\texttt{user\_id}, \texttt{target\_date}, \texttt{venue\_category} &
Returns POI candidates of the requested category from the nearest historical trajectories of the same user before the target date. \\

\texttt{search\_poi\_by\_coordinate} &
\texttt{latitude}, \texttt{longitude}, \texttt{distance}, \texttt{venue\_category} &
Searches nearby POI candidates around a coordinate anchor within a specified distance and filters them by the requested category. \\

\texttt{search\_poi\_by\_poi} &
\texttt{city\_id}, \texttt{venue\_id}, \texttt{distance}, \texttt{venue\_category} &
Searches nearby POI candidates around a concrete anchor POI. \\
\bottomrule
\end{tabular}
\caption{Tool set used by the searcher in \name{}.}
\label{tab-tool-set}
\end{table*}

\subsection{A.3 Hyperparameter Settings}
\label{sec-hyperparameter-settings}

We report the key hyperparameters used in the training pipeline of \name. The planner is first warmed up with supervised fine-tuning and then optimized with GRPO. The searcher is optimized with TACPO. Planner settings are summarized in Table~\ref{tab-planner-hparams}, and searcher settings are summarized in Table~\ref{tab-searcher-hparams}. Omitted options follow the default values of the training framework.

\subsection{A.4 Tool Set Definition}
\label{sec-tool-set-definition}
In \name, the searcher interacts with a mobility tool set to collect user context, obtain coarse plans, and retrieve candidate POIs.
To support these tool calls, we first construct a mobility database from the train set.
The database contains four core tables, namely \texttt{user}, \texttt{poi}, \texttt{trail}, and \texttt{trail\_point}, which store user profiles, POI metadata, trajectory records, and ordered check-in points, respectively.
To prevent temporal leakage, we enforce a strict target-date access-control rule at the tool layer.
During both training and inference, any tool call that requests trajectories on the target date itself or on later dates is rejected and returns no trajectory content.
The tools are divided into three groups according to their roles.
User-related tools retrieve the profile and historical trajectories of the target user.
The planning tool calls the planner to obtain a coarse itinerary for the target day.
POI retrieval tools search candidate venues and help the searcher progressively construct the final trajectory.
The complete tool set is summarized in Table~\ref{tab-tool-set}.

\subsection{A.5 Evaluation Metrics}
\label{app:metrics}

We evaluate whether generated trajectories match real trajectories at spatial, temporal, spatiotemporal, and semantic levels. For each metric, we first extract the corresponding statistic from both generated and real trajectories, normalize it into a probability distribution, and then compute Jensen-Shannon Divergence (JSD):
\begin{equation}
\mathrm{JSD}(P\Vert Q)=\frac{1}{2}\mathrm{KL}(P\Vert M)+\frac{1}{2}\mathrm{KL}(Q\Vert M),
\end{equation}
where $P$ and $Q$ denote the empirical distributions of real and generated trajectories, and $M=\frac{1}{2}(P+Q)$. Lower JSD indicates better distributional fidelity.

\paragraph{Step Distance (SD).}
Step Distance measures the spatial displacement between two consecutive check-ins. For a trajectory $Y=\langle y_1,\ldots,y_N\rangle$, where $y_n=(t_n,p_n,c_n)$ and each POI $p_n$ has coordinates $(\mathrm{lat}_n,\mathrm{lng}_n)$, we compute the Haversine distance between $p_n$ and $p_{n+1}$ for all consecutive pairs. The resulting distribution evaluates whether a model captures realistic movement behaviors across  both short and long distances.

\paragraph{Step Interval (SI).}
Step Interval measures the temporal gap between two consecutive check-ins. It captures the rhythm of user mobility, including frequent short transitions and longer stays between activities. Matching this distribution indicates that the generated trajectories preserve realistic temporal dynamics.

\paragraph{Daily Activity Routine Distribution (DARD).}
DARD evaluates whether generated trajectories reproduce daily semantic routines. We discretize a day into fixed time bins and map each POI category to an activity type. Each visit is represented as an activity-time pair, and the distribution over such pairs describes when different activities occur during the day. This metric captures routine-level patterns such as morning commuting, lunch visits and evening leisure.

\paragraph{Spatiotemporal Visits Distribution (STVD).}
STVD measures the joint distribution of visit locations and timestamps. We represent the urban space using POI identifiers and combine them with time bins to form spatiotemporal visit units. This metric evaluates whether generated trajectories match not only where users go or when they move, but also the coupled pattern of visiting specific areas at specific times.

\paragraph{Activity Probability (ActP).}
ActP measures the marginal distribution of activity types in the generated trajectories. After mapping POI categories to activity types, we compute the probability of each activity over all visits. This metric assesses whether the generated data preserves the semantic composition of real mobility.

\subsection{A.6 Prompt Template}
\label{sec-prompt-template}

We describe the prompt templates used in our experiments. Figure~\ref{fig:planner_prompt} presents the prompt for the planner. The prompt guides the planner to infer the user's mobility intent from both long-term profile attributes and recent trajectories. Based on this context, the planner generates a coarse itinerary that specifies the time windows and POI categories of the check-ins that the user is likely to make.

Figure~\ref{fig:searcher_prompt} presents the prompt for the searcher. It requires the model to first use user-related tools to collect user information, then call the \texttt{get\_plan} tool to obtain the coarse itinerary predicted by the planner, and finally use POI search tools to progressively search and localize trajectory points. The searcher is also required to output \texttt{<trail\_point>} blocks, which are used to locate the action tokens during training. To minimize prompt-induced bias, the prompt for general LLM baselines only removes the instructions related to the \texttt{get\_plan} tool and asks the model to generate the travel plan by itself. The tool set is also kept the same as \name except that the \texttt{get\_plan} tool is removed. For mobility generation LLMs, we follow the prompt format and tool definitions provided in their official implementations for inference.

\section{B. Additional Analysis}


\subsection{B.1 More Ablation Studies}
\label{sec:app_ablation}

\begin{table}[!t]
\centering
\begingroup
\scriptsize
\renewcommand{\arraystretch}{1.05}
\setlength{\aboverulesep}{0.2ex}
\setlength{\belowrulesep}{0.2ex}
\begin{tabular*}{\columnwidth}{@{\extracolsep{\fill}}lcccccc@{}}
\toprule
\textbf{Hyper.} & \textbf{Value} & \textbf{SD} & \textbf{SI} & \textbf{DARD} & \textbf{STVD} & \textbf{ActP} \\
\midrule
$\eta_+$ & 0.0   & \textbf{0.0173} & 0.0372 & \textbf{0.3140} & \textbf{0.5248} & \textbf{0.0476} \\
         & 0.1 & 0.0179 & \textbf{0.0366} & 0.3168 & 0.5259 & 0.0484 \\
         & 0.2 & 0.0188 & 0.0385 & 0.3284 & 0.5413 & 0.0501 \\
\midrule
$\eta_-$ & 0.4 & 0.0181 & 0.0378 & 0.3216 & 0.5325 & 0.0487 \\
         & 0.6 & \textbf{0.0173} & \textbf{0.0372} & \textbf{0.3140} & \textbf{0.5248} & \textbf{0.0476} \\
         & 0.8 & 0.0192 & 0.0387 & 0.3357 & 0.5480 & 0.0520 \\
\midrule
$\zeta_{\max}$ & 0.1 & \textbf{0.0170} & \textbf{0.0369} & 0.3175 & 0.5298 & 0.0485 \\
          & 0.2 & 0.0173 & 0.0372 & \textbf{0.3140} & \textbf{0.5248} & \textbf{0.0476} \\
          & 0.3 & 0.0195 & 0.0390 & 0.3418 & 0.5512 & 0.0525 \\
\bottomrule
\end{tabular*}
\endgroup
\caption{Hyperparameter sensitivity of TACPO averaged over three held-out cities.}
\label{tab:tacpo_hyper}
\end{table}

\paragraph{Effect of Hyperparameters in TACPO.}
We study the sensitivity of TACPO to its key hyperparameters. Specifically, $\eta_+$ and $\eta_-$ control the strength of effectiveness-aware rescaling for effective and ineffective actions, respectively, while $\zeta_{\max}$ controls the strength of position-aware rescaling for early trajectory decisions. The results are reported in Table~\ref{tab:tacpo_hyper}. Overall, TACPO is stable around the selected configuration. For $\eta_+$, setting it to $0.0$ achieves the best performance. $\eta_+$ controls the retained penalty for effective actions under negative advantages. Increasing it weakens this protection and reintroduces negative updates to useful decisions, which degrades performance. For $\eta_-$, the default value $0.6$ performs best. A smaller $\eta_-$ overly suppresses ineffective actions and harms exploration, while a larger value provides insufficient suppression for noisy positive credit. For $\zeta_{\max}$, the results of $0.1$ and $0.2$ are close, but further increasing it consistently degrades performance. This suggests that overly strong position-aware rescaling makes training overfit early POI grounding and weakens long-horizon trajectory coherence.

\subsection{B.2 Case Studies}
\label{sec:case}
In this section, we present several selected cases in which \name makes fully correct predictions, illustrating the reasoning patterns of \name across different user types. Figures~\ref{fig:student-agent-case}, \ref{fig:freelancer-agent-case}, and \ref{fig:service-worker-agent-case} show the trajectory generation process for a student, a freelancer, and a service industry worker, respectively. 
In each case, the searcher first invokes user-related tools to collect the user's profile and recent trajectories, which are then passed to the planner to obtain a coarse itinerary. Subsequently, POI-related tools are called to retrieve candidate POIs, and the complete trajectory is generated step-by-step.

\begin{figure*}[h]
\centering

\begin{promptbox}{Prompt Template of Planner}
\textbf{Role Definition}

You are an itinerary planning assistant. You are good at analyzing a user profile (daily routine, travel radius, preferences) together with recent POI visit trajectories (including timestamps and venue categories), and based on them predicting the types of POIs the user is likely to visit within uncertain time windows on a target day.
\par\smallskip
\textbf{Task Objective}

Your task is to analyze the user profile and recent trajectories, then generate a one-day travel prediction for the target date. You should predict a journey plan in CSV format, where each row contains a possible arrival time window and the likely `venue\_category` the user may visit in that window.
\par\smallskip
\textbf{Task Requirements}

Use the visible user profile and recent trajectories to make a plausible one-day prediction. Consider available information such as: whether the target day is a weekday or weekend, the user’s active-time boundaries, average active duration, average travel distance, recent POI visit patterns, and user profile attributes such as persona, age group, income level, commuting regularity, leisure preferences, and frequently visited places.
\par\smallskip
\textbf{User Occupation Definitions}

\begin{itemize}
\item Student: Highly fixed times, fairly fixed POIs, mostly short trips.
\item Office worker: Fixed morning/evening commute, stable POIs, short-to-medium distances, few stops.
\item Freelancer: Flexible timing, varied POIs such as home, coworking spaces, cafés, and other flexible work venues; mostly short-to-medium distances.
\item Visitor: Dispersed, high-frequency movement; many unfixed POIs such as attractions, dining, shopping, and entertainment areas.
\item Night-shift worker: Travel mainly at night and early morning; stable nighttime workplaces and 24-hour amenities.
\item Service industry worker: Irregular timing due to shifts; relatively fixed retail/food/service areas.
\item Field technician: Multiple sites in one day; many unfixed POIs and variable routing.
\item Family caregiver: Multi-leg short errands around household schedules; semi-fixed POIs such as schools, markets, healthcare, and parks.

\end{itemize}
\par\smallskip
\textbf{Output Format} 

<journey\_plan>
\par\smallskip
time\_window\_start, time\_window\_end, venue\_category
\par\smallskip
HH:MM, HH:MM, Category
\par\smallskip
</journey\_plan>

\par\smallskip
\textbf{Output Requirements} 
\begin{itemize}
\item A time window means the user may arrive at that POI type at some time within the interval; it is not the dwell duration.
\item Use `+1` when necessary to indicate the next calendar day, for example `02:50+1`.
\item A 20–40 minute window is preferred when reasonable.
\end{itemize}
\par\smallskip
\textbf{User Profile}: \texttt{\{user\_profile\}}
\par\smallskip
\textbf{Reference Trails}: \texttt{\{reference\_trails\}}
\par\smallskip
\textbf{Target Date}: \texttt{\{target\_date\}}, \texttt{\{target\_weekday\}}
\par\smallskip

Generate only the required tagged output.
\end{promptbox}
\caption{Training and inference prompt templates of the \name-Planner.}
\label{fig:planner_prompt}
\end{figure*}

\begin{figure*}[h]
\centering

\begin{promptbox}{Prompt Template of Searcher}
\textbf{Role Definition}

You are a user travel trajectory generation agent. The user input includes: user\_id, target\_date, and target\_weekday. Your task is to generate the user's concrete travel trajectory for target\_date based on the user's profile and recent trajectories.

\textbf{Workflow}

Please follow the workflow below to generate the trajectory.

\begin{itemize}
  \item Use the `get\_user\_profile` tool to retrieve the user's profile and long-term mobility preferences.
  \item Use the `get\_nearest\_dates` tool to search for historical dates near the target date that can serve as references.
  \item Use the `get\_user\_trails\_by\_dates` tool to select several reference dates and retrieve the corresponding historical trajectories.
  \item Use the `get\_plan` tool to obtain the user's coarse travel plan for target date. Your generated concrete trajectory must fully correspond to this coarse plan.
  \item Use the `search\_poi\_by\_user` tool and `search\_poi\_by\_coordinate` to search the first POI.
  \item Use `search\_poi\_by\_poi` to generate the remaining trail points step by step.
  \item After selecting any POI, immediately record it in the following format:
  
  \begin{promptcode}[title={Trail point record}]
<trail_point>{"step": "<index>", "timestamp":"HH:MM(+1)","venue_id":"<venue_id>","name":"<venue_name>"}</trail_point>
\end{promptcode}
  \item Continue until you generate a complete concrete travel plan that fully corresponds to the coarse travel plan.
\end{itemize}

\textbf{Requirements}

\begin{itemize}
  \item The final answer must contain exactly one JSON object.
  \item You may only use information returned by tools. Do not fabricate user information, trajectories, POIs, coordinates, or timestamps.
  \item Every planned segment in the coarse plan must correspond to exactly one concrete trail point with one concrete timestamp.
  \item Before searching for the next trail point, briefly state which point is currently selected and why.
  \item The final `trail` field in the JSON object must strictly correspond one-to-one to the previously output `<trail\_point>` records.
\end{itemize}

\textbf{Output Format}

After selecting the last trail point, combine all previously selected trail points into a single JSON object. The final output must consist of the last `<trail\_point>` record immediately followed by the JSON object, in the following form:
\par\smallskip
\begin{promptcode}[title={Final output format}]
<trail_point>{"step": "<last_poi>", "timestamp":"HH:MM(+1)","venue_id":"<venue_id>","name":"<venue_name>"}</trail_point>
{
  "user_id": "<user_id>",
  "target_date": "YYYY-MM-DD",
  "trail": [
    {
      "step": 1,
      "timestamp": "HH:MM(+1)",
      "venue_id": "<venue_id>",
      "name": "<venue_name>"
    }
  ]
}
\end{promptcode}

\textbf{Input} 

user\_id: \texttt{\{user\_id\}}; target\_date: \texttt{\{target\_date\}}; target\_weekday: \texttt{\{target\_weekday\}}

Goal: produce a concrete itinerary for the whole day using the tools.
You must keep the final answer stable and readable.

\end{promptbox}
\caption{Training and inference prompt templates of the \name-Searcher.}
\label{fig:searcher_prompt}
\end{figure*}

\begin{figure*}[t]
\centering
\begin{mobcasebox}{1: Student}
\fontsize{7.35}{7.90}\selectfont
\textbf{Input.} user\_id=4356; target date=2012-05-09, Wednesday. 

\textbf{Goal.} Produce a concrete itinerary for the whole day using the tools.

\textbf{Ground Truth Trajectory.}\par\vspace{1pt}
\begin{tabularx}{\linewidth}{@{}c c c l >{\raggedright\arraybackslash}X@{}}
\toprule
\textbf{Step} & \textbf{Time} & \textbf{Venue ID} & \textbf{Venue} & \textbf{Category} \\
\midrule
1 & 07:30 & 1918 & Fitness First & Gym and Studio / Gym \\
2 & 09:10 & 2693 & Ooh La La Dance Studio & Gym and Studio / Dance Studio \\
3 & 10:30 & 4262 & Unilodge on Swanston & College and University / College Residence Hall \\
\bottomrule
\end{tabularx}
\vspace{-1pt}

\noindent\begin{minipage}[t]{0.385\linewidth}
\textbf{User profile.}
\par\smallskip
\par\smallskip
\begin{mobjsonbox}
{
  "user_id": 4356,
  "city_name": "Melbourne",
  "city_id": 1,
  "persona": "Student",
  "family_income_level": "Upper Middle",
  "age_group": "18-24",
  "weekdays_travel_distance": "4-10",
  "weekends_travel_distance": "10-20",
  "weekdays_active_window_start": "07:30",
  "weekdays_active_window_end": "11:30",
  "weekends_active_window_start": "05:10",
  "weekends_active_window_end": "11:50",
  "weekdays_avg_active_hours": 2.6,
  "weekends_avg_active_hours": 5.1,
  "commuting_regularity": "Flexible",
  "leisure_category_preferences": [
    "Gym and Studio",
    "Cafe",
    "Performing Arts Venue",
    "Art Gallery"
  ],
  "leisure_time_preference_day_of_week": "Balanced",
  "leisure_time_preference_time_of_day": [
    "Morning(6-12)",
    "Nighttime(22-6)"
  ],
  "frequently_visited_locations": [
    "Fitness First",
    "Chadstone - The Fashion Capital",
    "Apple Chadstone"
  ]
}
\end{mobjsonbox}

\par\smallskip
\par\smallskip
\par\smallskip
\par\smallskip

\textbf{Planner reasoning excerpt.}
\par\smallskip
\par\smallskip
\begin{mobplannerbox}
<think>
... The user's weekday active window is quite distinct, starting at 07:30 and ending at 11:30, indicating a morning-heavy schedule ... Looking at the recent trajectories, there is a clear pattern emerging for weekdays, specifically Wednesdays. The user consistently starts their day early, around 07:20 to 07:30, visiting a Gym and Studio ... Following the gym, there is a visit to a Dance Studio ... and finally a College and University residence. The travel distance ... is very short, around 0.51 km ... Considering the target date is a Wednesday, I should expect the user to follow this established morning routine ...
</think>

<journey_plan>
time_window_start, time_window_end, venue_category
07:20, 07:50, Gym and Studio
08:50, 09:20, Gym and Studio
10:20, 10:50, College and University
</journey_plan>
\end{mobplannerbox}

\par\smallskip
\par\smallskip
\par\smallskip
\par\smallskip

\textbf{Final Output.}
\par\smallskip
\par\smallskip
\begin{mobjsonbox}
{
  "user_id": "4356",
  "target_date": "2012-05-09",
  "trail": [
    {
      "step": 1,
      "timestamp": "07:30",
      "venue_id": "1918",
      "name": "Fitness First"
    },
    {
      "step": 2,
      "timestamp": "09:10",
      "venue_id": "2693",
      "name": "Ooh La La Dance Studio"
    },
    {
      "step": 3,
      "timestamp": "10:30",
      "venue_id": "4262",
      "name": "Unilodge on Swanston"
    }
  ]
}
\end{mobjsonbox}
\end{minipage}\hfill
\begin{minipage}[t]{0.595\linewidth}
\textbf{Searcher trace.}

\begin{mobreasonbox}
<reason action="a_1" role="decide_tool_call">
The first planned segment is in the "Gym and Studio" category, occurring between 07:20 and 07:50. I will now retrieve candidate POIs from two sources: those the user has visited recently in this category, and those near the geographic center of previous Gym and Studio visits on Wednesdays.
</reason>
\end{mobreasonbox}
\begin{mobtoolcallbox}
<tool_call action="a_1">
search_poi_by_user(user_id=4356, target_date="2012-05-09", venue_category="Gym and Studio")
</tool_call>
\end{mobtoolcallbox}
\begin{mobtoolrespbox}
<tool_response training="masked">
candidates=[Ooh La La Dance Studio(2693, visit_count=2), Fitness First(1918, visit_count=1), Melbourne City Baths(1764, visit_count=1)]
</tool_response>
\end{mobtoolrespbox}
\begin{mobtoolcallbox}
<tool_call action="a_1">
search_poi_by_coordinate(lat=-37.810272, lng=144.964771, distance=10000, category="Gym and Studio")
</tool_call>
\end{mobtoolcallbox}
\begin{mobtoolrespbox}
<tool_response training="masked">
top_candidates=[Fitness First(1918, 195.54m), Ooh La La Dance Studio(2693, 195.54m), Melbourne City Baths(1764, 407.76m), ...]
</tool_response>
\end{mobtoolrespbox}
\begin{mobreasonbox}
<reason action="a_1" role="select_poi">
... Given the user's profile, which includes a preference for "Gym and Studio" locations, and the fact that "Fitness First" is both a recent visit and the most frequently visited venue, I will select "Fitness First" as the first trail point. The time window is 07:20-07:50, so a reasonable check-in time is 07:30.
</reason>
\end{mobreasonbox}
\begin{mobtrailbox}
<trail_point action="a_1 -> y_1">
{"step":"1", "timestamp":"07:30", "venue_id":"1918", "name":"Fitness First"}
</trail_point>
\end{mobtrailbox}

\begin{mobreasonbox}
<reason action="a_2" role="decide_next_tool_call">
Now, I will proceed to the second planned segment: "Gym and Studio" between 08:50 and 09:20. I will use the previously selected POI ("Fitness First") as the anchor point and search for nearby Gym and Studio POIs.
</reason>
\end{mobreasonbox}
\begin{mobtoolcallbox}
<tool_call action="a_2">
search_poi_by_poi(city_id=1, venue_id=1918, distance=1000, venue_category="Gym and Studio")
</tool_call>
\end{mobtoolcallbox}
\begin{mobtoolrespbox}
<tool_response training="masked" action_context="a_2">
top_candidates=[Fitness First(1918, 0.0m), Ooh La La Dance Studio(2693, 391.09m), ...]
</tool_response>
\end{mobtoolrespbox}
\begin{mobreasonbox}
<reason action="a_2" role="select_poi">
The candidate POIs near "Fitness First" include "Ooh La La Dance Studio" ... Given the user's preference for Gym and Studio locations and the fact that it is a recent visit aligned with the historical pattern, I will select "Ooh La La Dance Studio" as the second trail point. The time window is 08:50-09:20, so a reasonable check-in time is 09:10.
</reason>
\end{mobreasonbox}
\begin{mobtrailbox}
<trail_point action="a_2 -> y_2">
{"step":"2", "timestamp":"09:10", "venue_id":"2693", "name":"Ooh La La Dance Studio"}
</trail_point>
\end{mobtrailbox}

\begin{mobreasonbox}
<reason action="a_3" role="decide_next_tool_call">
Now, I will proceed to the third planned segment: "College and University" between 10:20 and 10:50. I will use the previously selected POI ("Ooh La La Dance Studio") as the anchor point and search for nearby College and University POIs.
</reason>
\end{mobreasonbox}
\begin{mobtoolcallbox}
<tool_call action="a_3">
search_poi_by_poi(city_id=1, venue_id=2693, distance=1000, venue_category="College and University")
</tool_call>
\end{mobtoolcallbox}
\begin{mobtoolrespbox}
<tool_response training="masked" action_context="a_3">
top_candidates=[RMIT 51.03.07(6493, 112.22m), Unilodge on Swanston(4262, 122.42m), ...]
</tool_response>
\end{mobtoolrespbox}
\begin{mobreasonbox}
<reason action="a_3" role="select_poi">
The candidate POIs near "Ooh La La Dance Studio" include "Unilodge on Swanston" (venue_id: 4262), which is a recent visit and aligns with the user's historical pattern. Given the user's preference for College and University locations, I will select "Unilodge on Swanston" as the third trail point. The time window is 10:20-10:50, so a reasonable check-in time is 10:30.
</reason>
\end{mobreasonbox}
\begin{mobtrailbox}
<trail_point action="a_3 -> y_3">
{"step":"3", "timestamp":"10:30", "venue_id":"4262", "name":"Unilodge on Swanston"}
</trail_point>
\end{mobtrailbox}
\end{minipage}
\end{mobcasebox}
\caption{Case study for a student.}
\label{fig:student-agent-case}
\end{figure*}

\begin{figure*}[t]
\centering
\begin{mobcasebox}{2: Freelancer}
\fontsize{7.45}{8.05}\selectfont
\textbf{Input.} user\_id=195764; target date=2012-11-25, Sunday. 

\textbf{Goal.} Produce a concrete itinerary for the whole day using the tools.

\textbf{Ground Truth Trajectory.}\par\vspace{1pt}
\begin{tabularx}{\linewidth}{@{}c c c l >{\raggedright\arraybackslash}X@{}}
\toprule
\textbf{Step} & \textbf{Time} & \textbf{Venue ID} & \textbf{Venue} & \textbf{Category} \\
\midrule
1 & 01:20 & 7330 & Goblin & Cafe / Cafe \\
2 & 03:20 & 1598 & Caffe Il Vizio & Cafe / Cafe \\
3 & 04:30 & 1874 & Coles & Food and Beverage Retail / Grocery Store \\
\bottomrule
\end{tabularx}
\vspace{-1pt}

\noindent\begin{minipage}[t]{0.385\linewidth}
\textbf{User profile.}
\par\smallskip
\par\smallskip
\begin{mobjsonbox}
{
  "user_id": 195764,
  "city_name": "Sydney",
  "city_id": 2,
  "persona": "Freelancer",
  "family_income_level": "Middle",
  "age_group": "24-35",
  "weekdays_travel_distance": "1-4",
  "weekends_travel_distance": "1-4",
  "weekdays_active_window_start": "00:50",
  "weekdays_active_window_end": "09:40",
  "weekends_active_window_start": "23:10",
  "weekends_active_window_end": "07:40+1",
  "weekdays_avg_active_hours": 3.8,
  "weekends_avg_active_hours": 5.8,
  "commuting_regularity": "Flexible",
  "leisure_category_preferences": [
    "Cafe",
    "Coffee Shop",
    "Dessert Shop"
  ],
  "leisure_time_preference_day_of_week": "Balanced",
  "leisure_time_preference_time_of_day": [
    "Nighttime(22-6)",
    "Morning(6-12)"
  ],
  "frequently_visited_locations": []
}
\end{mobjsonbox}
\par\smallskip
\par\smallskip
\par\smallskip
\par\smallskip
\textbf{Planner reasoning excerpt.}
\par\smallskip
\par\smallskip
\begin{mobplannerbox}
<think>
... I need to consider the user's occupation as a Freelancer, which typically implies a flexible schedule ... the weekend active window is similarly shifted, starting at 23:10 and ending at 07:40 the next day ... The user's leisure preferences include Cafe, Coffee Shop, and Dessert Shop, primarily during Nighttime and Morning slots ...

Examining the recent trajectories from the previous weekend, there is a clear pattern emerging. On Saturday, the user started their activity around 00:30 at a Coffee Shop, moved to a Cafe around 03:20, and then visited a Food and Beverage Retail location in the early morning. On Sunday, the pattern is even more consistent: starting around 01:20 at a Cafe, followed by another Cafe visit at 03:20, and ending with a Grocery Store visit around 04:30 ... The travel distances ... fit within the user's stated average weekend travel distance of 1-4 km ...
</think>
<journey_plan>
time_window_start, time_window_end, venue_category
01:00, 01:30, Cafe
03:00, 03:30, Cafe
04:20, 04:50, Food and Beverage Retail
</journey_plan>
\end{mobplannerbox}
\par\smallskip
\par\smallskip
\par\smallskip
\par\smallskip
\textbf{Final Output.}
\par\smallskip
\par\smallskip
\begin{mobjsonbox}
{
  "user_id": "195764",
  "target_date": "2012-11-25",
  "trail": [
    {
      "step": 1,
      "timestamp": "01:20",
      "venue_id": "7330",
      "name": "Goblin"
    },
    {
      "step": 2,
      "timestamp": "03:20",
      "venue_id": "1598",
      "name": "Caffe Il Vizio"
    },
    {
      "step": 3,
      "timestamp": "04:30",
      "venue_id": "1874",
      "name": "Coles"
    }
  ]
}
\end{mobjsonbox}
\end{minipage}\hfill
\begin{minipage}[t]{0.595\linewidth}
\textbf{Searcher trace.}

\begin{mobreasonbox}
<reason action="a_1" role="decide_tool_call">
The first planned segment is in the time window 01:00-01:30 under the category "Cafe". I will now retrieve candidate POIs from two sources: those the user has visited recently in the "Cafe" category, and those near the geographic center of the user's previous Cafe visits on Sundays.
</reason>
\end{mobreasonbox}
\begin{mobtoolcallbox}
<tool_call action="a_1">
search_poi_by_user(user_id=195764, target_date="2012-11-25", venue_category="Cafe")
</tool_call>
\end{mobtoolcallbox}
\begin{mobtoolrespbox}
<tool_response training="masked" action_context="a_1">
candidates=[Goblin(7330, visit_count=1), Plunge(2402, visit_count=1)]
</tool_response>
\end{mobtoolrespbox}
\begin{mobtoolcallbox}
<tool_call action="a_1">
search_poi_by_coordinate(lat=-33.889781, lng=151.139210, distance=2000, category="Cafe")
</tool_call>
\end{mobtoolcallbox}
\begin{mobtoolrespbox}
<tool_response training="masked" action_context="a_1">
top_candidates=[Goblin(7330, 0.0m), Plunge(2402, 219.92m), Sideways Deli Cafe(1645, 1272.1m), ...]
</tool_response>
\end{mobtoolrespbox}
\begin{mobreasonbox}
<reason action="a_1" role="select_poi">
The candidate POIs ... include "Goblin" and "Plunge" ... Given the user's preference for Cafe locations and the fact that "Goblin" is both a recent visit and the most central point, I will select "Goblin" as the first trail point. The time window is 01:00-01:30, so a reasonable check-in time is 01:20.
</reason>
\end{mobreasonbox}
\begin{mobtrailbox}
<trail_point action="a_1 -> y_1">
{"step":"1", "timestamp":"01:20", "venue_id":"7330", "name":"Goblin"}
</trail_point>
\end{mobtrailbox}

\begin{mobreasonbox}
<reason action="a_2" role="decide_next_tool_call">
Now, I will proceed to the second planned segment: time window 03:00-03:30 under the category "Cafe". I will use the previously selected POI ("Goblin") as the anchor point and search for nearby Cafe POIs.
</reason>
\end{mobreasonbox}
\begin{mobtoolcallbox}
<tool_call action="a_2">
search_poi_by_poi(city_id=2, venue_id=7330, distance=3000, venue_category="Cafe")
</tool_call>
\end{mobtoolcallbox}
\begin{mobtoolrespbox}
<tool_response training="masked" action_context="a_2">
top_candidates=[Goblin(7330, 0.0m), Plunge(2402, 219.92m), Caffe Il Vizio(1598, 1791.97m), ...]
</tool_response>
\end{mobtoolrespbox}
\begin{mobreasonbox}
<reason action="a_2" role="select_poi">
The candidate POIs near "Goblin" include ... "Caffe Il Vizio". Given the user's preference for Cafe locations and the fact that "Caffe Il Vizio" is a recent visit, I will select "Caffe Il Vizio" as the second trail point. The time window is 03:00-03:30, so a reasonable check-in time is 03:20.
</reason>
\end{mobreasonbox}
\begin{mobtrailbox}
<trail_point action="a_2 -> y_2">
{"step":"2", "timestamp":"03:20", "venue_id":"1598", "name":"Caffe Il Vizio"}
</trail_point>
\end{mobtrailbox}

\begin{mobreasonbox}
<reason action="a_3" role="decide_next_tool_call">
Now, I will proceed to the third planned segment: time window 04:20-04:50 under the category "Food and Beverage Retail". I will use the previously selected POI ("Caffe Il Vizio") as the anchor point and search for nearby Food and Beverage Retail POIs.
</reason>
\end{mobreasonbox}
\begin{mobtoolcallbox}
<tool_call action="a_3">
search_poi_by_poi(city_id=2, venue_id=1598, distance=2000, venue_category="Food and Beverage Retail")
</tool_call>
\end{mobtoolcallbox}
\begin{mobtoolrespbox}
<tool_response training="masked" action_context="a_3">
top_candidates=[Coles(1874, 1.92m), Norton Street Grocer(1935, 17.72m), IGA Lilyfield(8306, 1372.97m), ...]
</tool_response>
\end{mobtoolrespbox}
\begin{mobreasonbox}
<reason action="a_3" role="select_poi">
The candidate POIs near "Caffe Il Vizio" include "Coles" and "Norton Street Grocer". "Coles" is the most plausible choice given the user's preference for grocery stores and its recent visit. The time window is 04:20-04:50, so a reasonable check-in time is 04:30.
</reason>
\end{mobreasonbox}
\begin{mobtrailbox}
<trail_point action="a_3 -> y_3">
{"step":"3", "timestamp":"04:30", "venue_id":"1874", "name":"Coles"}
</trail_point>
\end{mobtrailbox}
\end{minipage}
\end{mobcasebox}
\caption{Case study for a freelancer.}
\label{fig:freelancer-agent-case}
\end{figure*}

\begin{figure*}[t]
\centering
\begin{mobcasebox}{3: Service Industry Worker}
\fontsize{7.20}{7.75}\selectfont
\textbf{Input.} user\_id=210653; target date=2012-12-29, Saturday. 

\textbf{Goal.} Produce a concrete itinerary for the whole day using the tools.

\textbf{Ground Truth Trajectory.}\par\vspace{1pt}
\begin{tabularx}{\linewidth}{@{}c c c c l >{\raggedright\arraybackslash}X@{}}
\toprule
\textbf{Step} & \textbf{Time} & \textbf{Venue ID} & \textbf{Venue} & \textbf{Category} \\
\midrule
1 & 04:40 & 4624 & Gloria Jean's Coffees & Coffee Shop / Coffee Shop \\
2 & 05:30 & 1960 & Casula Mall & Shopping Mall / Shopping Mall \\
3 & 07:10 & 5348 & Woolworths & Food and Beverage Retail / Grocery Store \\
\bottomrule
\end{tabularx}
\vspace{0.1cm}

\noindent\begin{minipage}[t]{0.385\linewidth}
\textbf{User profile.}
\par\smallskip
\par\smallskip
\begin{mobjsonbox}
{
  "user_id": 210653,
  "city_name": "Sydney",
  "city_id": 2,
  "persona": "Service industry worker",
  "family_income_level": "Middle",
  "age_group": "18-24",
  "weekdays_travel_distance": "1-4",
  "weekends_travel_distance": "20-40",
  "weekdays_active_window_start": "00:10",
  "weekdays_active_window_end": "08:20",
  "weekends_active_window_start": "02:10",
  "weekends_active_window_end": "07:20",
  "weekdays_avg_active_hours": 0.8,
  "weekends_avg_active_hours": 3.9,
  "commuting_regularity": "Flexible",
  "leisure_category_preferences": [
    "Coffee Shop",
    "Stadium"
  ],
  "leisure_time_preference_day_of_week": "Balanced",
  "leisure_time_preference_time_of_day": [
    "Nighttime(22-6)",
    "Morning(6-12)"
  ],
  "frequently_visited_locations": [
    "Gloria Jean's Coffees",
    "Casula Mall",
    "Woolworths",
    "Big W",
    "McDonald's"
  ]
}
\end{mobjsonbox}
\par\smallskip
\par\smallskip
\par\smallskip
\par\smallskip
\textbf{Planner reasoning excerpt.}
\par\smallskip
\par\smallskip
\begin{mobplannerbox}
<think>
... I need to consider the user's occupation as a service industry worker, which typically implies flexible scheduling and potentially non-standard active hours ... The weekday active window starts around 00:10 and ends at 08:20, while the weekend window is similar, starting at 02:10 and ending at 07:20 ... This indicates a strong preference for late-night to early-morning activity, likely corresponding to shift work or post-shift leisure.

... The user's frequently visited locations include coffee shops, shopping malls, and grocery stores ... On a recent Saturday, the user visited a coffee shop around 04:40, followed by a shopping mall, and then a grocery store by 07:10. This suggests a routine where the user becomes active very early, grabs coffee, and concludes with errands or food retail visits ...
</think>
<journey_plan>
time_window_start, time_window_end, venue_category
04:30, 05:00, Coffee Shop
05:20, 05:50, Shopping Mall
07:10, 07:40, Food and Beverage Retail
</journey_plan>
\end{mobplannerbox}
\par\smallskip
\par\smallskip
\par\smallskip
\par\smallskip
\textbf{Final Output.}
\par\smallskip
\par\smallskip
\begin{mobjsonbox}
{
  "user_id": "210653",
  "target_date": "2012-12-29",
  "trail": [
    {
      "step": 1,
      "timestamp": "04:40",
      "venue_id": "4624",
      "name": "Gloria Jean's Coffees"
    },
    {
      "step": 2,
      "timestamp": "05:30",
      "venue_id": "1960",
      "name": "Casula Mall"
    },
    {
      "step": 3,
      "timestamp": "07:10",
      "venue_id": "5348",
      "name": "Woolworths"
    }
  ]
}
\end{mobjsonbox}
\end{minipage}\hfill
\begin{minipage}[t]{0.595\linewidth}
\textbf{Searcher trace.}

\begin{mobreasonbox}
<reason action="a_1" role="decide_tool_call">
The first planned segment is in the "Coffee Shop" category, occurring between 04:30 and 05:00. I will retrieve candidate POIs from two sources: recently visited Coffee Shop POIs and nearby Coffee Shop POIs around the previous Saturday coffee-shop coordinate.
</reason>
\end{mobreasonbox}
\begin{mobtoolcallbox}
<tool_call action="a_1">
search_poi_by_user(user_id=210653, target_date="2012-12-29", venue_category="Coffee Shop")
</tool_call>
\end{mobtoolcallbox}
\begin{mobtoolrespbox}
<tool_response training="masked" action_context="a_1">
candidates=[Krema Bar(5475, visit_count=1), Gloria Jean's Coffees(4624, visit_count=1), Gloria Jean's Coffees(4672, visit_count=1)]
</tool_response>
\end{mobtoolrespbox}
\begin{mobtoolcallbox}
<tool_call action="a_1">
search_poi_by_coordinate(lat=-33.937679, lng=150.844985, distance=10000, category="Coffee Shop")
</tool_call>
\end{mobtoolcallbox}
\begin{mobtoolrespbox}
<tool_response training="masked" action_context="a_1">
top_candidates=[Gloria Jean's Coffees(4624, 0.0m), Gloria Jean's Coffees(4672, 5204.25m), Gloria Jean's Coffees(2834, 9549.23m)]
</tool_response>
\end{mobtoolrespbox}
\begin{mobreasonbox}
<reason action="a_1" role="select_poi">
... The user's profile shows a preference for Coffee Shop locations, and "Gloria Jean's Coffees" is a frequently visited location. The most plausible and consistent choice is "Gloria Jean's Coffees" (venue_id: 4624), which is both a recent visit and at the geographic center. The time window is 04:30-05:00, so a reasonable check-in time is 04:40.
</reason>
\end{mobreasonbox}
\begin{mobtrailbox}
<trail_point action="a_1 -> y_1">
{"step":"1", "timestamp":"04:40", "venue_id":"4624", "name":"Gloria Jean's Coffees"}
</trail_point>
\end{mobtrailbox}

\begin{mobreasonbox}
<reason action="a_2" role="decide_next_tool_call">
Now, I will proceed to the second planned segment: "Shopping Mall" between 05:20 and 05:50. I will use the selected coffee shop as the anchor point and search for nearby Shopping Mall POIs.
</reason>
\end{mobreasonbox}
\begin{mobtoolcallbox}
<tool_call action="a_2">
search_poi_by_poi(city_id=2, venue_id=4624, distance=10000, venue_category="Shopping Mall")
</tool_call>
\end{mobtoolcallbox}
\begin{mobtoolrespbox}
<tool_response training="masked" action_context="a_2">
top_candidates=[Carnes Hill Marketplace(2229, 50.97m), The Valley Plaza(1089, 3959.13m), Casula Mall(1960, 5240.86m), ...]
</tool_response>
\end{mobtoolrespbox}
\begin{mobreasonbox}
<reason action="a_2" role="select_poi">
The candidate POIs for the Shopping Mall segment include several local malls. The user's profile and historical trajectory include "Casula Mall", so I will select "Casula Mall" as the second trail point. The time window is 05:20-05:50, so a reasonable check-in time is 05:30.
</reason>
\end{mobreasonbox}
\begin{mobtrailbox}
<trail_point action="a_2 -> y_2">
{"step":"2", "timestamp":"05:30", "venue_id":"1960", "name":"Casula Mall"}
</trail_point>
\end{mobtrailbox}

\begin{mobreasonbox}
<reason action="a_3" role="decide_next_tool_call">
Now, I will proceed to the third planned segment: "Food and Beverage Retail" between 07:10 and 07:40. I will use "Casula Mall" as the anchor point and search for nearby grocery or food-retail POIs.
</reason>
\end{mobreasonbox}
\begin{mobtoolcallbox}
<tool_call action="a_3">
search_poi_by_poi(city_id=2, venue_id=1960, distance=10000, venue_category="Food and Beverage Retail")
</tool_call>
\end{mobtoolcallbox}
\begin{mobtoolrespbox}
<tool_response training="masked" action_context="a_3">
top_candidates=[Coles(5197, 59.35m), Dan Murphy's(4343, 519.86m), Coles(1647, 3795.81m), Woolworths(5348, 5230.59m), ...]
</tool_response>
\end{mobtoolrespbox}
\begin{mobreasonbox}
<reason action="a_3" role="select_poi">
The Food and Beverage Retail candidates include Coles, Dan Murphy's, and Woolworths. "Woolworths" is a frequently visited location in the user's profile and aligns with the user's routine. The time window is 07:10-07:40, so a reasonable check-in time is 07:10.
</reason>
\end{mobreasonbox}
\begin{mobtrailbox}
<trail_point action="a_3 -> y_3">
{"step":"3", "timestamp":"07:10", "venue_id":"5348", "name":"Woolworths"}
</trail_point>
\end{mobtrailbox}
\end{minipage}
\end{mobcasebox}
\caption{Case study for a service industry worker.}
\label{fig:service-worker-agent-case}
\end{figure*}

\end{document}